\documentclass[11pt,letterpaper]{article}
\usepackage[T1]{fontenc}
\usepackage[utf8]{inputenc}
\usepackage{amsmath,amssymb,amsthm}
\usepackage{mathpazo}

\usepackage[scaled=.91]{helvet}
\usepackage{graphicx,xcolor,booktabs,tabularx,array,geometry,fancyhdr,titlesec,caption,cite}
\usepackage[expansion=true]{microtype}
\usepackage[bookmarksnumbered,colorlinks=true]{hyperref}
\definecolor{rust}{HTML}{AD432A}\definecolor{ink}{HTML}{172F46}\definecolor{sea}{HTML}{006B66}\definecolor{slate}{HTML}{465D70}
\definecolor{rulec}{HTML}{AFBFC9}
\hypersetup{pdfauthor={Ming Li},pdftitle={Training-Free One-Shot Learning Across Domains},pdfsubject={Choosing a representation and a comparison under one-shot constraints},linkcolor=sea,citecolor=sea,urlcolor=sea}
\newcommand{\papertitle}{Training-Free One-Shot Learning Across Domains}
\newcommand{\partnamehere}{}
\titleformat{\section}{\sffamily\bfseries\color{ink}\fontsize{16.2}{19.8}\selectfont}{\color{sea}\thesection}{.72em}{}
\titleformat{\subsection}{\sffamily\bfseries\color{ink}\fontsize{12.0}{14.2}\selectfont}{\color{sea}\thesubsection}{.62em}{}
\titlespacing*{\section}{0pt}{7pt}{5pt}
\titlespacing*{\subsection}{0pt}{5pt}{1.5pt}
\renewcommand{\arraystretch}{1.12}
\newcommand{\side}[1]{\textbf{\color{ink}#1.}\enspace}
\newcommand{\fig}[2][1]{\par\begingroup\centering\includegraphics[width=#1\linewidth]{figures/#2.pdf}\par\endgroup}
\newcommand{\fc}[1]{\begingroup\captionof{figure}{#1}\par\endgroup\vspace{3pt}}
\newcommand{\tc}[1]{\begingroup\captionof{table}{#1}\par\endgroup}
\newcommand{\tab}[2][10]{\par\begingroup\centering\fontsize{#1}{\fpeval{1.2*#1}}\selectfont #2\par\endgroup}
\newcommand{\spread}[1]{\begin{tabular*}{\linewidth}{@{\extracolsep{\fill}}#1@{}}}
\newcommand{\done}{\end{tabular*}}
\newcommand{\ind}{\mathbf{1}}
\newcommand{\EE}{\mathbb{E}}
\newcommand{\Emax}{E_{\max}}

\newcommand{\q}{\hfill\ensuremath{\square}}
\newcommand{\theo}[2]{\par\textbf{\color{ink}Theorem #1\enspace (#2).}\enspace}
\newcommand{\prop}[2]{\par\textbf{\color{ink}Proposition #1\enspace (#2).}\enspace}
\newcommand{\pf}{\par\emph{Proof.}\enspace}

\newcommand{\pg}{\clearpage}
\newcommand{\half}{\tfrac12}
\newcommand{\Ebi}{E_{\leftrightarrow}}
\newcommand{\ce}[1]{\left\lceil #1\right\rceil}
\newcommand{\F}{\mathcal F}
\newcommand{\col}[1]{\textcolor{sea}{\textbf{#1}}}

\newcommand{\wh}{\widehat}

\newcommand{\dd}{\mathrm{d}}
\newcommand{\sref}[1]{Supplement~\ref{#1}}
\newcommand{\brief}[1]{\par{\fontsize{9.65}{11.75}\selectfont\color{slate}#1\par}}

\newcolumntype{Y}{>{\raggedright\arraybackslash}X}
\newcommand{\warn}[1]{\textcolor{rust}{\textbf{#1}}}
\newcommand{\supphead}[2]{\phantomsection\hypertarget{val#1}{}\pdfbookmark[1]{#2}{secval#1}\section*{\textcolor{sea}{V#1}\quad #2}}
\begin{document}
\fontsize{10.95}{13.8}\selectfont
\setlength\abovedisplayskip{5pt}\setlength\belowdisplayskip{5pt}
\setlength\abovedisplayshortskip{3pt}\setlength\belowdisplayshortskip{3pt}
\thispagestyle{plain}
\pdfbookmark[1]{Training-Free One-Shot Learning Across Domains}{title}
\begin{center}
{\fontsize{18.9}{22.2}\selectfont\bfseries\color{ink}\papertitle\par}
\vspace{4pt}
{\large\bfseries Ming Li\textsuperscript{1,2}}\par
{\small \textsuperscript{1}Beijing Institute of Mathematical Science and Applications, Beijing, China\\
\textsuperscript{2}Cheriton School of Computer Science, University of Waterloo, Waterloo, Ontario, Canada\\
\href{mailto:mli@uwaterloo.ca}{mli@uwaterloo.ca}}\par
\vspace{1.5pt}
{\small\color{sea}29 December 2026\par}
\end{center}
\vspace{-6pt}
\begingroup
\leftskip=11pt\rightskip=11pt
\fontsize{10.25}{12.55}\selectfont
\textbf{\sffamily\color{sea}Abstract}\enspace%

Which features should we compare when we have one labeled example per class? A change in handwriting can preserve the letter and obscure the identity of its writer. The universality of Information Distance allows a different explanation for each pair of objects. We ask how to choose a comparison in practice when the task is known and the examples are given. Using earlier labeled studies, we fixed a rule that averages twelve rankings for language identification and uses one method for each of four other tasks. We then tested it on new sources in these five task families. Across 40,000 decisions in 20 settings, the rule scored 79.78\%. Choosing the best individual method or the average ranking in hindsight for each setting gave 80.77\%. The mean gap was 0.99 percentage points. The one-sided 95\% upper bound was 2.16 points, so we could not establish that the gap was at most two points. Combining helped most on short language samples. The rule used 5.95 scores per candidate on average. Combining everywhere used 11 and scored 79.52\%.\par
\endgroup
\section{What is left to learn after pretraining?}\label{sec:introduction}
A machine may have watched a pen draw thousands of letters before seeing the first example of a particular writer's signature. A pause halfway through a stroke can help identify the writer. To read the letter, we may want to remove precisely that clue. The drawing is the same. The useful evidence depends on the question.

Rare cases arise even in large collections. In EPIC-KITCHENS-100, 86 infrequent verbs together account for about a fifth of the training instances \cite{epic}. A familiar action can also acquire a new meaning when a particular user demonstrates it. What matters is how often the learner has seen the distinction it must now make.

Large language models can use examples in context \cite{brown}, and their recall of facts can depend on how often those facts occurred in pretraining \cite{kandpal}. Joint-embedding predictive architectures (JEPA) learn visual representations by predicting features of hidden regions in images or video \cite{ijepa,vjepa}. Such experience supplies much of what a new example means. The long tail still leaves a practical question. Given just one labeled example of each alternative, what evidence should decide the next case?

\subsection{Choosing what to compare}
Suppose a passage is the only example of its class. To identify its language, short groups of letters can be informative even when no phrase recurs. To recognize a revised copy of the same document, a single long passage shared by both versions may be decisive. The choice of comparison depends on what the class means.

A learner may be able to ask for a more revealing example. Here the examples are given. We know the task type, see one labeled reference per class and classify each query on its own. Training-free means that we fit nothing to the new task.
\pg

\section{Which one-shot problem do we have?}\label{sec:settings}
One example can be a letter, a book or a demonstration lasting several minutes. Four questions help specify what the learner can do with it.

\subsection{What answer is required?}
\tab[10.25]{\begin{tabularx}{\linewidth}{@{}>{\raggedright\arraybackslash}p{1.43in}YY@{}}\toprule
Task & An example & Judge success by\\\midrule
Recognition & One sample of each writer. Who wrote a new word? & How often the first choice is right among the offered writers.\\[3pt]
Verification or detection & One recording of a call. Did that bird call again? It may be absent. & Misses at a specified false alarm rate, including trials without the bird.\\[3pt]
Retrieval & One drawing of a symbol. Which inscriptions should we inspect? & How often the right answer appears in a list of a given length.\\[3pt]
Learning a rule or action & One demonstration of folding a sheet. Fold a new sheet. & Success on new inputs where competing rules give different actions.\\\bottomrule\end{tabularx}}
\tc{These tasks can share examples. Nearest-neighbor recognition always gives a name, even when the right answer is absent. A demonstration can also specify a task \cite{duan}. Several rules may fit it yet agree on the answer to one query \cite{liQuery}.\label{tab:settings}}

\subsection{Where did the knowledge come from?}
A rule that lets ink move slightly already encodes prior knowledge. Lake et al.\ studied other alphabets to learn how people form characters \cite{lake}. Other methods learn from earlier classes \cite{fei,meta,deep}. Dvornik et al.\ use new examples to select among pretrained features \cite{sur}.

\subsection{What else is available now?}
State whether the learner sees meaningful class names, extra unlabeled data or feedback. An \emph{inductive} classifier sees one query at a time. A \emph{transductive} procedure can use other queries \cite{tim}. If each class appears once in a batch, assigning one query can eliminate a choice for another. Also report any fitting on the new task. Aligning each query afresh can leave all parameters fixed.

\subsection{Who chooses the example?}\label{sec:acquire}
\side{Passive observation}A host puts a blue mug on the top shelf. The host may reserve that shelf for all mugs or for all blue dishes. Both rules fit. Where does a white mug go?

\side{Active choice}If you can choose one dish to watch, pick a blue bowl. Only the color rule puts it on top. Under that rule the white mug goes elsewhere. Choose an example that separates rules that disagree on the query.

\side{Clarification}A reply can follow either kind of example. Count it separately. An example that leaves two possible answers can suffice if one reliable yes-or-no question separates them \cite{liBounds}.

\side{Experimental design}A robot can press on a spring once to tell whether it is soft or stiff. For each allowed force, estimate how often sensor noise would lead to a wrong answer. Pick the force with the lowest error.

\side{Our setting}We test passive, closed-set recognition. Each of $M$ numbered classes supplies one labeled reference. The query belongs to one of them. We choose features and methods by task type using earlier studies. The classifier receives no other queries or replies. Section~\ref{sec:bio} also considers a list of answers.
\pg

\section{A different observer may be right each time}\label{sec:universality}
An \emph{observer} chooses what to record and how to compare it. One observer might compare outlines, another the directions of short strokes. In the example below each column represents a Lao letter to be matched to one of ten references in another font.

\fig[.715]{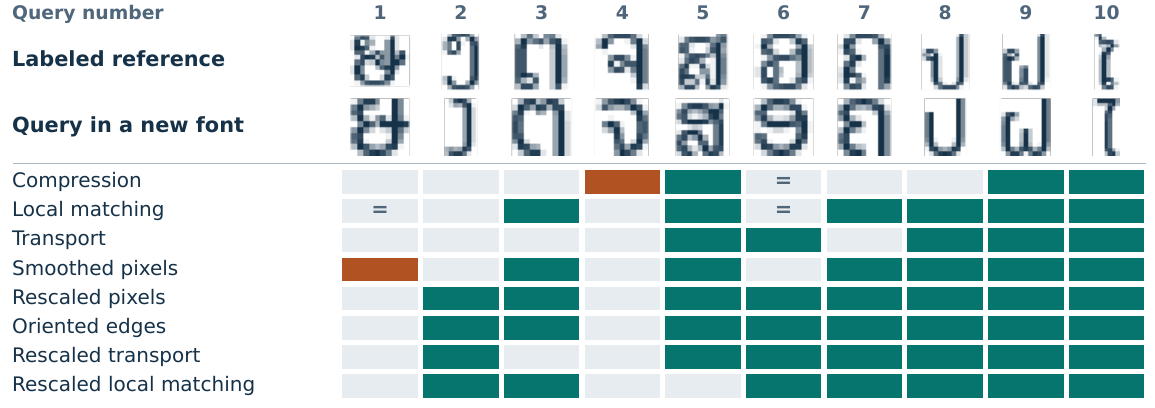}
\fc{A colored cell marks a unique correct match. Orange means that only one observer found it. An equals sign marks a tie for first that includes the correct letter. We selected this example after scoring (\sref{ap:cells}).\label{fig:lao}}

Only the blurred image comparison uniquely identifies the first letter. Only compression does so for the fourth. Every letter has a successful observer, yet none succeeds throughout. In 378 of 2,240 earlier ten-way tasks, every query had a strictly correct observer, yet none got all ten right even allowing ties. A fixed combination solved 86 of those 378 tasks. Knowing that somebody is right leaves the problem of deciding whom to trust.

\subsection{Why begin with Information Distance?}
A photograph can be reduced to a thumbnail by a short instruction. Recovering the photograph requires the missing details. To judge how well two objects explain each other, we charge the longer description. Let $K(x\mid y)$ be the length in bits of the shortest self-delimiting program producing $x$ from $y$. For a fixed shared context, write \cite{bennett,liK,bau}
\[
  \Emax(q,r)=\max\{K(r\mid q), K(q\mid r)\}.
\]
Suppose a particular observer can describe each object given the other. A universal decoder can read the name of the observer and then use its code. For each pair, the extra cost is bounded by the length of a program specifying that observer plus a machine constant. \emph{The observer may change with the pair.} Theorem~1 in \sref{ap:theory} makes the coding conditions precise.

\textbf{\color{ink}What separates the winner?}\enspace A false reference may also have a short description. Theorem~2 bounds classification error when the true pair has a short two-way description and each rival is sufficiently surprising in at least one direction. Different rivals can fail in different directions. Requiring a single explanation or program across rivals can cost extra evidence (\sref{ap:lists} and \sref{ap:program}).

\textbf{\color{ink}What can we compute?}\enspace Compression measures reuse, local matching checks for parts, and transport compares their amounts. The universal distance is uncomputable. Its guarantee concerns a code for a pair. It does not tell us which comparison to choose from the references alone or guarantee the accuracy of averaging ranks. We chose the rule below using earlier labeled tasks. In a separate study, checking both directions raised accuracy from 81.96\% to 83.89\% for the strongest match. Averaging the two-way scores reached 87.79\% (final supplementary note).
\pg

\section{How to select the method before a query arrives}\label{sec:conclusion}
A red circle and a blue square are the two references. A red square arrives. Choose the circle if the label means color and the square if it means shape. All the observations are identical in the two problems. An automatic procedure given those observations alone cannot always choose correctly (\sref{ap:formulas}).

\subsection{Start with the change the label should survive}
Write down what the label means, what may change, and how the example was recorded. A pen can slow down without changing the letter. A software release can change a file without changing its role. Ask which observations should recur and which differences would exclude a rival.

\side{Check the references}Apply a proposed change to the references when possible. Does it turn one into another? Does the representation make two different labels identical? Stability alone is too weak. Capital letters kept their height within two pixels across fonts in 96.65\% of our comparisons, yet height picked the correct letter against a random rival only 52.17\% of the time (\sref{ap:size}).

\subsection{The five choices fixed for the new test}
\tab[10.1]{\begin{tabularx}{\linewidth}{@{}>{\raggedright\arraybackslash}p{1.31in}Y>{\raggedright\arraybackslash}p{2.01in}@{}}\toprule
Task & What to compute & When to question it\\\midrule
Printed character in a new font & Compare where strokes run in each direction (\texttt{Edges}). & Absolute size is lost. Keep it if it distinguishes labels.\\[4pt]
Same icon in a different design & Use the same edge comparison (\texttt{Edges}). & A replacement picture can preserve the function and lose the shape. Seek context.\\[4pt]
Language of a new passage & Average the rankings of all twelve text methods (\texttt{Pool}) at every length tested. & We retained letters a--z. The rule loses evidence if the script or accents matter.\\[4pt]
Same Python file in a later release & Compare frequencies of overlapping groups of five letters (\texttt{TV5}). & Check whether the passages are likely to share code or only a style of writing.\\[4pt]
Project that issued a message & Measure how well the two texts share a model for the next letter given the preceding two (\texttt{KT2}). & Common boilerplate may recur across different projects.\\\bottomrule\end{tabularx}}
\tc{Rule used in test III. The task is supplied in advance. The middle column was frozen before scoring. The last column gives reasons to check the assumptions. These checks never change the scored prediction.\label{tab:use}}

\subsection{If your task is outside the table}
Use \textbf{local matching} when the same part can recur without changing the label. Use \textbf{balanced transport} when relative amounts distinguish classes and the recording preserves them. If event order matters, try \textbf{time alignment}. If passages recur at unknown lengths, try \textbf{compression}. These are starting choices. Sections~\ref{sec:choose} and \ref{sec:order} show how changes in the recording can reverse the ranking.

In 23 earlier comparisons, transport on oriented ink cells beat Euclidean distance 16 times. Against local matching it won 8, tied 2 and lost 13 (\sref{ap:repair}).

\side{Before relying on the answer}Choose a second comparison in advance. If it changes the winner and you can ask for evidence, seek an example that separates the two interpretations (Section~\ref{sec:acquire}). Otherwise follow the original rule, including its tie policy. Agreement alone gives no probability of being right.
\pg

\section{A prospective test on new sources}\label{sec:study}
How much accuracy do we give up by choosing a comparison before seeing any answers? We knew the task and had one reference per class. We fixed the choices in Table~\ref{tab:use} and evaluated them without revision.

\subsection{Which evidence was available when we chose?}
In test I we chose methods by judgment. For test II we used the best individual method in each family on I. Only after seeing II did we let rank averaging compete on I. It won for language alone. The revised rule scored \textbf{80.43\%} on II. That result informed development. We fixed the revised rule before evaluating it on new sources in test III.

\tab[10.05]{\spread{lrrr}\toprule
How the method was chosen & Test I & Test II & Test III\\\midrule
Initial judgment & \textbf{74.68} &78.06& ---\\
Best individual on I by task & --- &\textbf{78.93}&78.03\\
Allow the combined ranking to compete on I & --- &80.43& \col{79.78}\\
Combine for every task &76.80&79.54&79.52\\\midrule
Best individual in each setting, in hindsight &77.45&80.07&79.39\\
Best individual or combination, in hindsight & --- &81.36&80.77\\\bottomrule\done}
\tc{Accuracy in percent. Bold marks the rule specified in advance for each test. Dashes indicate comparisons omitted here. Test I had 21 settings. Tests II and III each had 20. The last two rows use evaluation labels to choose separately in each setting.\label{tab:prospective}}

The first two tests compared the planned choice with the best individual in each setting. Their gaps were 2.77 and 1.14 points, with upper bounds of 3.91 and 2.26. For test III we gave the benchmark the same new option as the rule. A comparison limited to single methods would favor a rule allowed to combine them.
\subsection{The primary comparison}
Test III used new fonts, icon collections, translated messages, Python files and English message catalogs. Each setting fixes the source pair and, for text, the sample length and sampling procedure. Each of 20 settings included 200 random draws of ten classes. For each draw we supplied one reference per class and answered ten queries separately. Settings received equal weight. The benchmark could choose any one of eight image or twelve text methods, or the average ranking for that medium, for a whole setting. It could never switch methods after learning the answer to a particular query.

\side{Our criterion}We specified in advance that the one-sided 95\% upper bound on the mean gap should be at most two percentage points. We resampled whole draws within settings, keeping methods paired and accounting for selection of the best competitor (\sref{ap:price}).

\side{Result}Across 40,000 decisions the fixed rule achieved \col{79.78\%} (95\% interval 79.47--80.08\%). The best available choice reached \textbf{80.77\%}. The mean gap was \textbf{0.99 points}. Its upper bound was \warn{2.16}, so the study did not establish the two-point target. The rule matched the best accuracy in ten settings and came within two points in eighteen. The median gap was 0.05 points.

\side{Scope}The 20 settings draw on ten source groups. Several lengths share a source. The intervals describe new draws from these materials. Transfer to an unfamiliar task family remains open. Supplements V1--V3 give the protocol and results.
\pg

\section{When does combining methods help?}\label{sec:price}
Two passages can share spelling without sharing phrases. One method counts short groups of letters. Another asks how many bits a shared model saves. How should we compare their advice when one reports a distance and the other a coding gain?

\subsection{Give every ranking equal weight}
We use a Borda count with ties \cite{ho}. Give each candidate one point for every alternative it beats and half a point for every tie, including itself. Average these scores across methods and choose the highest average. Each ranking has equal weight, even if two are highly correlated. A method that ties every candidate leaves the result unchanged.

\fig{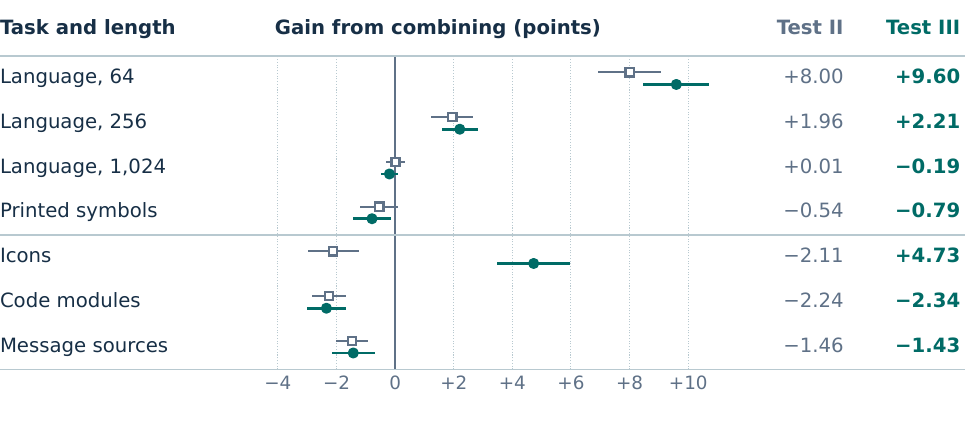}
\fc{Change in accuracy when we combine all methods instead of using the single method selected on test I. Squares show test II, circles show test III. Lines give paired 95\% intervals conditional on the material. The language comparison is against three-letter frequencies. The other four comparisons use the single methods in Table~\ref{tab:use}. Each language row averages three application pairs.\label{fig:gaps}}

\side{Short language samples}Combining won all six test III settings with 64 or 256 letters. At 64 letters it raised accuracy from 43.50\% to 53.10\%, a gain of 9.60 points $[8.49,10.66]$. At 256 the gain was 2.21 $[1.63,2.79]$. At 1,024 it was $-0.19$ $[-0.43,0.05]$. In a retrospective calculation, the three 64-letter settings accounted for 82.6\% of the net gain over one method per task across all 20 settings. The rule combined at all three lengths.

\side{A closer look at one decision}Three-letter counts put German and Dutch jointly first for a German query. Four longer counts tied all ten languages. Letter pairs and the two models with one or two letters of context favored German. The mean rank scores were 7.125 for German and 6.750 for Dutch. This example comes from query 9 in the first 64-letter Studio draw, selected after scoring. Here combining broke a tie even though several methods supplied no evidence.

\side{What we recommend}On short samples of the languages studied, combine when the comparisons are affordable. For long samples with a strict computation budget, three-letter counts are a reasonable alternative to test. No length threshold was fitted or validated. For code and message sources the simpler choices won on average in both studies.
\pg

\section{What the average conceals}\label{sec:fail}
A small gap tells us how well we chose among the available methods. It says little about whether we can rely on the answer. On Inkscape icons the best method missed nearly two drawings in three.

\tab[10.3]{\spread{lrrrrr}\toprule
Task in test III & Settings & Rule & Best & Mean gap & Largest gap\\\midrule
Printed characters &3&92.63&94.05&1.42&2.50\\
Redrawn icons &2&43.15&48.23&5.08&\warn{10.15}\\
Language identification &9&80.61&80.85&0.24&1.95\\
Code modules &4&80.35&80.73&0.38&1.43\\
Message sources &2&92.23&93.11&0.89&1.67\\\midrule
All settings &20&\textbf{79.78}&\textbf{80.77}&\textbf{0.99}&10.15\\\bottomrule\done}
\tc{Accuracy (\%) and gaps in points. Best averages the highest accuracy in each setting, including the combined ranking. Differences use unrounded values. The largest two losses were on GIMP icons and Balinese characters.}

\subsection{A failure that changes the advice}
On GIMP icons, edge directions scored 51.90\%, local matching 62.05\% and rank averaging 61.83\%. GIMP alone accounts for 51\% of the total gap. On Inkscape, edges led with 34.40\% and averaging gave 33.93\%. A new picture can preserve an icon's function while replacing every stroke. A tooltip or the surrounding menu may then be more useful than its outline. For a new collection, set the minimum acceptable accuracy in advance and test both edges and averaging. Supplement~V2 reports an exploratory comparison.

\side{A separate stress test}We also specified 14 settings using other scripts, translated lists of names and two more software libraries. Accuracy was 76.03\% against 76.67\% in hindsight. The gap was 0.64 points, with an upper bound of 1.83. The main failure came with 1,024 letters of translated names. Combining achieved 75.80\%, while the order-two model reached 83.85\%. This panel omits icons and message sources. We report it separately.

\subsection{Is it worth choosing when to combine?}
\tab[10.15]{\spread{lrrr}\toprule
Alternative to the fixed rule & Accuracy & Rule's gain & Paired 95\% interval\\\midrule
One method per task, triples for language &78.03&$+1.74$&$[1.55,1.93]$\\
Combine on every task &79.52&$+0.26$&$[0.05,0.46]$\\
Edges for all images, order-two coding for text &77.31&$+2.47$&$[2.23,2.71]$\\\bottomrule\done}
\tc{Test III with equal weight per setting. The rule averaged 5.95 scores per candidate versus 11 for pooling everywhere, about 46\% fewer. Scores differ in cost. We did not measure the corresponding change in runtime.}

Nine of the 20 settings concern language. Giving the five families equal weight changes the rule's advantage from $+0.26$ to $-0.04$ points $[-0.37,0.28]$. The rule scores 77.79\% and pooling everywhere scores 77.83\%. The practical gain here is similar accuracy with fewer comparisons.

\side{Sensitivity to the task mix}We also omitted one family at a time after scoring. With equal weights on the remaining settings, the rule trailed pooling by 0.27 points without NumPy and led by 0.81 without icons.
\pg

\section{When should every part count?}\label{sec:choose}
Consider two strings, \emph{aaab} and \emph{abbb}. They have the same two letters. They differ in how often each letter occurs. Should that difference count against a match?

\side{Local matching}For each part, find the closest part in the other object. Average the cost in both directions. All three copies of \emph{a} may use the same partner. With a cost of one for unequal letters and zero otherwise, the strings match at zero cost. This comparison alone cannot recover the missing counts.

\side{Balanced transport}Give each letter a quarter of the total weight. Each copy can supply only its own quarter. Two copies of \emph{a} must therefore match \emph{b}, at a total cost of one half. For drawings we can charge the squared distance moved instead. The minimum cost is then the squared Wasserstein distance (\sref{ap:formulas}).

\fig[.80]{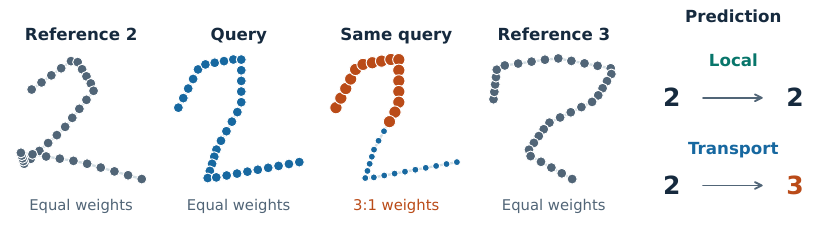}
\fc{A handwritten 2 from PenDigits \cite{pen}. We tripled the weight of the first half of the recorded points without moving any of them. Transport now calls it a 3. Local matching still calls it a 2.\label{fig:pen}}

\subsection{Changing what the instrument records}
We represented each time series by 32 points and randomly chose its first or last half to receive triple weight. Does it matter whether the reference and the query emphasize the same half?

\tab[10.15]{\spread{lrrrr}\toprule
Where we tripled the weight & Local & Transport & Difference & 95\% interval\\\midrule
Nowhere &52.39&54.29&$+1.89$&$[1.23,2.56]$\\
Same half in both &51.51&54.43&\col{$+2.93$}&$[2.21,3.66]$\\
Query only &52.08&45.51&$-6.56$&$[-7.33,-5.80]$\\
Opposite halves &51.76&30.99&\col{$-20.77$}&$[-21.57,-19.96]$\\\bottomrule\done}
\tc{Ten time-series datasets from the UEA archive \cite{uea}, with 12,100 decisions per row. Accuracies (\%) weight datasets equally. Differences are transport minus local in percentage points, calculated before rounding. \sref{ap:series} gives the individual results.\label{tab:mass}}

\side{Repair the sampling}Transport won when the same half was emphasized. It lost when only the query changed. In a separate experiment we changed the time spent on half of a pen path, leaving less detail on the other half. Placing the observed points at equal distances along the path raised transport accuracy on PenDigits from 26.95\% to 47.05\%. Local matching after the same repair reached 49.55\% (\sref{ap:repair}). Time alignment by dynamic time warping averaged 61.34\% on the ten original series.

\textbf{\color{ink}Why try Wasserstein distance?}\enspace Matching parts one to one gives a way to describe either object using the other. A code gives a cost in bits. In a model of motion through a viscous medium, the least excess work in fixed time is proportional to squared Wasserstein distance \cite{bb,aurell}. Li et al.~\cite{liDiffusion} use this observation to motivate a squared displacement cost in one-shot learning. The coding and physical arguments have different units (\sref{ap:link}).
\pg

\section{When does compression help?}\label{sec:order}
\emph{abab} and \emph{aabb} have the same letter counts. Pairs distinguish them. What length matters in a document? Compression has helped compare genomes and trace chain letters \cite{genome,chain}.

Compare the compressed sizes of two texts separately and together in both orders \cite{sim,comp,keogh,gzip}. DEFLATE reuses passages of varying lengths (\sref{ap:formulas}).

\subsection{Two excerpts from the same source}
Identify a Python file from its later version using only letters. Aligned windows share a relative position. Distant windows come from opposite ends. We included five-letter counts as a control.

\tab[9.7]{\spread{llrrrrr}\toprule
Test & Excerpts & Letters & Overlap & Compression & Five letters & Best\\\midrule
I & Aligned &512&59.99&95.72&96.33&96.65\\
I & Far apart &512&0.05&45.17&54.19&54.35\\
I & Aligned &2,048&79.03&99.85&99.75&99.85\\
I & Far apart &2,048&0.17&74.10&81.03&81.03\\\midrule
II & Aligned &512&74.24&99.03&99.35&99.35\\
II & Far apart &512&0.15&43.98&50.38&50.38\\
II & Aligned &2,048&87.75&\col{99.95}&99.90&99.95\\
II & Far apart &2,048&0.24&70.43&73.78&73.78\\\midrule
III & Aligned &512&---&99.75&99.85&99.95\\
III & Far apart &512&---&42.89&47.42&48.85\\
III & Aligned &2,048&---&100.00&100.00&100.00\\
III & Far apart &2,048&---&67.00&74.13&74.13\\\bottomrule\done}
\tc{Overlap counts shared 32-letter stretches up to the smaller multiplicity, as a percentage of all stretches. We measured it after scoring I and II. The last three columns show accuracy (\%). Best includes all twelve methods.\label{tab:code}}

On long aligned excerpts, compression led five-letter counts by 0.05 points $[-0.10,0.25]$ in II and tied in III. Five-letter counts won all six distant comparisons.

\subsection{A test where short patterns tell us nothing}
Each class permutes the same 64 four-letter words. With 16 identical separators between words and at both ends, any stretch of at most 16 letters touches at most one word. Its count cannot reveal order.

Shuffling eight blocks per text preserved order inside each block. Compression and 32-letter counts scored 100\%. Shorter counts up to length 16 scored 10\%, as expected by chance. Shuffling individual words reduced the first two scores to 9.80\% and 10.06\% (\sref{ap:protocol}).

\textbf{\color{ink}Which alternatives count?}\enspace Against local matching and transport on raw ink or single letters, compression won 11 of 20 settings in test II. Against all individual methods it won once and tied twice.

\side{Retrospective check on test III}Choosing the best of these three methods in hindsight for each setting gave 75.06\%, below the fixed single-method rule at 78.03\%. Local matching led on the five image settings, letter transport on the six shorter language settings and compression on the other nine, including one tie.
\pg

\section{From a reference folder to an answer}\label{sec:run}
Put one file per class in a folder. Use each filename, without its extension, as the class label. Keep the query in a separate file. The program reads one query at a time. It reports all tied winners. A check supplies a second opinion and leaves the primary choice unchanged.

\subsection{An example to run immediately}
The reader kit is in \texttt{anc/kit} in the source package. Its \texttt{examples/language/refs} folder contains a text in each of three languages. Run the following from \texttt{anc/kit} with Python 3. Text comparisons use only the standard library.
\par\noindent\resizebox{\linewidth}{!}{\ttfamily\color{sea}python oneshot.py language examples/language/refs examples/language/query.txt -{}-length 80 -{}-check TV3}\par
\brief{The language default is \texttt{Pool}. Use \texttt{-{}-method Pool} explicitly with earlier editions of the software.}
The program folds case, removes accents and keeps the first 80 letters a--z of each text. The twelve-method average selects French with a score of 2.25, followed by Spanish at 1.417 and English at 0.833. The separate check compares frequencies of triples by total variation, half the sum of absolute differences. French is closest at 0.808. Agreement on this illustration is no measure of confidence. For the ten-way evaluation see Section~\ref{sec:study}.

\subsection{A choice that reverses when repetitions count}
In the kit's \texttt{sensor} example, the query records 24 zeros followed by eight tens. Reference A records eight zeros and 24 tens. B records 24 ones and eight elevens. An uneven sampling rate can make the counts unreliable. A process monitor may measure dwell time deliberately.

\tab[10.15]{\spread{lrrl}\toprule
Mean squared costs & A & B & First choice\\\midrule
Local matching &0&1&A, if repetitions are incidental\\
Balanced transport &50&1&B, if the proportions are evidence\\\bottomrule\done}
\tc{A has all the right values, but half of the mass must move ten units. B moves every unit by one. Run \texttt{series} with \texttt{-{}-method Local -{}-check W}. The \texttt{order} example reverses a trace. Only alignment preserves its direction among these three methods.}

\subsection{A choice that matters more than the distance}
\fig[.80]{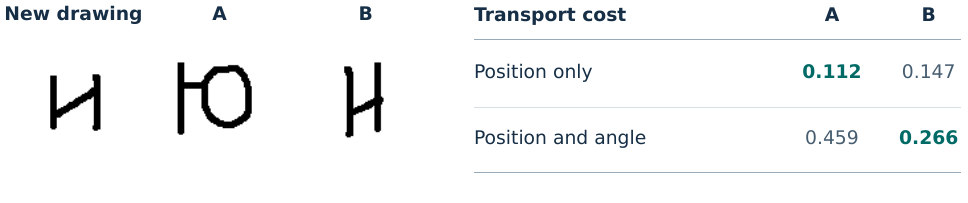}
\fc{One of 400 Omniglot decisions \cite{lake,lakeprogress}, selected after scoring. A and B are candidates 17 and 8 of run 16, item 6. Each row marks the lowest cost among twenty candidates. B is correct.\label{fig:omni}}

A has a loop where the query has a straight stroke. B preserves the slanting bar. Adding orientation to the cost of moving ink raised the number correct from 277 to 357. With orientation retained, local matching got 356. Here the decisive step was choosing what to record (\sref{ap:omni}).

\side{A check with a guarantee}Suppose a measuring device puts every query within distance $r$ of its own reference. For a metric, separation above $2r$ between all references guarantees a correct nearest match. The references give the separations. The bound $r$ must come from the device or a model (\sref{ap:formulas}).
\pg

\section{What might a second observer see?}\label{sec:bio}
Stripes distinguish a zebra from a horse. To distinguish that same zebra from a tiger, the shape of its head may matter more.

\subsection{A repertoire of features}
From 1.46 million human judgments about 1,854 objects, Hebart et al.\ \cite{hebart} inferred 49 dimensions, including roundness, color and texture. Retaining the strongest 6 to 11 dimensions separately for each object preserved 95 to 99\% of their model's predictive performance. Dimensions derived from behavior also predicted activity across human visual cortex \cite{contier}.

In a word-learning study, two- and three-year-olds extended a new name using shape for objects without eyes and both shape and texture for objects with eyes \cite{jones}. Children also treated objects and substances differently \cite{soja}. Trained monkeys could use a cue to judge motion or color in the same display \cite{mante}. These findings support flexible feature use. They leave the one-shot mechanism open.

\side{A test of the idea}Even with fixed vectors and an ordinary dot product, the advantage of $a$ over $b$ for a query $q$ is $\sum_d q_d(a_d-b_d)$. Changing $b$ can change the largest term. To test active choice, keep the query and true reference fixed, vary the rival, and ask which hidden feature a person will pay to inspect. Test whether the requests and errors on unfamiliar objects can be predicted better than by the fixed model.

\subsection{One answer or a list for inspection?}
A warning from one observer may justify a closer look. Larger fish shoals made faster and more accurate decisions under threat \cite{ward}. Fish with experience of different steps helped a group reach food \cite{webster}. In a visual task, human pairs could perform worse than their stronger member when sensitivities differed greatly \cite{bahrami}.

We took the two best individual methods per family on I, A and B. On II we kept one name if they agreed and two if they differed.

\tab[10.0]{\spread{lrr}\toprule
Exploratory rule & Names per query & Correct name included\\\midrule
A alone &1.000&78.93\%\\
A and its runner-up on disagreement &1.121&81.40\%\\
B and its runner-up on disagreement &1.121&81.87\%\\
Both first choices &1.121&82.14\%\\
Two highest combined ranks on disagreement &1.121&82.15\%\\\bottomrule\done}
\tc{The last four lists have equal length on each trial. A test of vigilance would also need absent targets and matched false-alarm rates (\sref{ap:extra} and the final supplementary note).\label{tab:two}}

Per 100 queries the two first choices avoided 3.21 misses and added 8.88 wrong names over A alone. Ignoring computation, this pays when a miss costs more than 2.77 wrong inspections.

\subsection{Conclusion}
A different observer may be right each time. Ask what the label should survive. Use transport when relative amounts persist and local matching when repetition is incidental. Combining helped most for short language samples. Our fixed rule used fewer scores than pooling everywhere at similar accuracy. It came within 0.99 points of the best choices in hindsight on average. The upper bound of 2.16 leaves the two-point target open.
\pg

\phantomsection\pdfbookmark[1]{References}{refs}
\begingroup
\fontsize{9.1}{10.65}\selectfont

\endgroup

\clearpage\phantomsection\pdfbookmark[1]{Guide to the supplement}{guide}
\section*{Guide to the supplement}
\tab[10.0]{\begin{tabularx}{\linewidth}{@{}Yp{1.2in}@{}}\toprule
Question & Where to look\\\midrule
How was the new test conducted? What were the 34 results? & \hyperlink{val1}{V1}--\hyperlink{val3}{V3}\\
What was decided for the two earlier tests? & \ref{ap:protocol}--\ref{ap:price}\\
What can Information Distance guarantee for a single decision? & \ref{ap:theory}--\ref{ap:sep}, \ref{ap:finite}\\
How do we compare in both directions and protect a margin? & \ref{ap:rule}--\ref{ap:stability}\\
What does one explanation or program cost across rivals? & \ref{ap:lists}--\ref{ap:program}\\
When do counts and sampling matter? & \ref{ap:mass}--\ref{ap:text}, \ref{ap:repair}\\
Can agreement or a simulated change guide a decision? & \ref{ap:old}--\ref{ap:cells}\\
How do we implement the three methods and repeat Omniglot? & \ref{ap:formulas}--\ref{ap:omni}\\
Can we choose a feature or justify hearing a second observer? & \ref{ap:size}, \ref{ap:extra}\\\bottomrule\end{tabularx}}

\subsection*{Running the comparisons on your data}
\side{Set the task first}The command is \texttt{python oneshot.py TASK FOLDER QUERY}. Give the label as the filename stem. Each folder contains one file per class. These are the test III defaults in the current kit. The generic tasks \texttt{text}, \texttt{image} and \texttt{series} require an explicit \texttt{-{}-method}. To compare assumptions, add \texttt{-{}-check} followed by another method.

\tab[10.0]{\begin{tabularx}{\linewidth}{@{}p{1.12in}p{.8in}Y@{}}\toprule
Task & Default & Input and limitations\\\midrule
\texttt{glyph}, \texttt{icon} & \texttt{Edges} & One clean symbol per image. Use dark ink on white, or specify light ink or an alpha mask. Trimming and resizing discard absolute size.\\[3pt]
\texttt{language} & \texttt{Pool} & At least 32 letters a--z after case folding and decomposition. Use \texttt{-{}-length} for a common length and \texttt{-{}-method TV3} to use triples alone.\\[3pt]
\texttt{module} & \texttt{TV5} & Source excerpts with the same letter normalization. Punctuation and digits disappear. Use only if losing them is appropriate.\\[3pt]
\texttt{project} & \texttt{KT2} & Messages with recurring short contexts. This score compares shared and separate next-letter models given two preceding letters.\\[3pt]
\texttt{series} & Choose & Numeric CSV without headings, one time step per row. Use common units. \texttt{W} and \texttt{Local} resample to 32 positions. \texttt{DTW} uses the ordered input.\\\bottomrule\end{tabularx}}
\tc{Use these defaults for similar tasks. The program always compares with the supplied classes. If the true class can be absent, collect examples with absent targets before choosing a rejection threshold.}

\textbf{\color{ink}What is affordable?}\enspace For $n$ equally weighted points and a fixed number of coordinates, local matching uses $O(n^2)$ distance comparisons per candidate. A dense assignment for transport can take $O(n^3)$ time. Rank pooling evaluates eight image or twelve text comparisons. Pooling costs depend on the underlying methods. The supplied examples illustrate behavior and do not estimate future accuracy.

\brief{\textbf{Acknowledgments.} Supported in part by NSERC grant OGP0046506. OpenAI's ChatGPT assisted with theory, literature searches, experimental design, programming, analysis, figures and manuscript preparation. The recognition algorithms use no language model.}
\pg

\appendix
\renewcommand{\partnamehere}{Supplementary materials}
\setcounter{equation}{0}\renewcommand{\theequation}{S\arabic{equation}}
\setcounter{table}{0}\renewcommand{\thetable}{S\arabic{table}}
\setcounter{figure}{0}\renewcommand{\thefigure}{S\arabic{figure}}
\renewcommand{\theHequation}{sup.\arabic{equation}}
\renewcommand{\theHtable}{sup.\arabic{table}}
\renewcommand{\theHfigure}{sup.\arabic{figure}}
\fontsize{10.55}{13.22}\selectfont
\phantomsection\pdfbookmark[0]{Supplementary materials}{supplement}
\supphead{1}{Protocol for the prospective validation}
\label{ap:val}
\subsection*{Separation of design and evaluation}
In test I we first compared individual methods. After observing test II we expanded the options to include an equal-weight average of ranks. We applied the expanded menu to test I means, with equal weights for settings in each task. This gave the choices used in test III.

\tab[10.05]{\spread{llrrl}\toprule
Family & Best individual on I & Accuracy & Pool on I & Fixed for III\\\midrule
Printed character & Edges &96.18&93.43&Edges\\
Icon & Edges &44.47&43.31&Edges\\
Language & TV3 &75.69&78.52&Pool\\
Module & TV5 &82.82&79.85&TV5\\
Project & KT2 &89.78&88.26&KT2\\\bottomrule\done}
\tc{Historical development accuracies (\%). Within each family choose the larger of the two numbers. No test III performance enters this comparison.}

After inventorying sources and before scoring, we recorded the tasks, processing, exclusions, sample sizes, rules, benchmark and statistic internally. All 34 settings qualified. We kept every choice. The original plan's SHA-256 digest begins \texttt{5779a1c25a4c2e53}. We changed only the filename and heading for release. The revised heading gives the distributed plan a digest beginning \texttt{56a2b7f1cae35155}. Neither digest establishes the date.

\subsection*{Information and scoring}
Each of 200 draws per setting samples ten distinct classes uniformly. Each class supplies one labeled reference and one query. Reference and query orders are permuted independently. For every query we predict using only the references and that query. Neither query order nor the fact that each answer appears once is used. The study reuses source material across draws. For a fixed image collection, much of the variation comes from changing the nine rivals.

We used the preprocessing and eight image or twelve text methods detailed in \sref{ap:protocol}. Scores have larger values for better matches. Let $s_{ij}$ be the score of reference $i$ under method $j$ for the current query. With $\eta=10^{-10}$ and $J$ methods the pooled score is
\[
 B_i=\frac1J\sum_{j=1}^{J}\sum_{k=1}^{10}
 \left[\ind\{s_{ij}-s_{kj}>\eta\}+\half\ind\{|s_{ij}-s_{kj}|\le\eta\}\right].
\]
A true label among $k$ labels within $\eta$ of the top score receives $1/k$ credit. Other answers receive zero. The rule tied on 0.60\% of primary decisions.

\side{Inference}For setting $c$ the benchmark maximizes mean credit across all individuals and the pool. We subtract the fixed rule's mean credit and average the differences over 20 settings. We used the bound in \sref{ap:price} with the pool included, 10,000 bootstrap replicates and seed 802603. The primary upper bound was 2.1571 points. Group-specific and pairwise intervals are descriptive, without multiplicity adjustment. The separate stress panel cannot change the primary verdict.

\textbf{\color{ink}What is new?}\enspace No retained image mask or complete normalized stream matched the recorded hashes of the earlier two tests. Languages, software ecosystems, phrases and visual motifs can recur. This is a prospective test on new source material in the same research workflow. Independent replication by another group remains open.
\pg
\supphead{2}{All 20 primary settings}
\label{ap:valprimary}
\begingroup\renewcommand{\arraystretch}{1.075}
\tab[9.9]{\begin{tabular*}{\linewidth}{@{\extracolsep{\fill}}llrlrrr@{}}\toprule
\textbf{Source / length}&\textbf{Rule}&\textbf{Acc.}&\textbf{Top single}&\textbf{Acc.}&\textbf{Pool}&\textbf{Gap}\\\midrule
Balinese & Edges & 85.85 & Blur & 88.35 & 83.52 & \warn{2.50} \\
Grantha & Edges & 99.65 & Blur$^{*}$ & 100.00 & 99.73 & 0.35 \\
Myanmar & Edges & 92.40 & Blur & 93.80 & 92.30 & 1.40 \\
\addlinespace[3.4pt]
Inkscape & Edges & 34.40 & Edges & 34.40 & 33.93 & 0.00 \\
GIMP & Edges & 51.90 & Local & 62.05 & 61.83 & \warn{10.15} \\
\addlinespace[3.4pt]
Studio 64 & Pool & 49.03 & KT1 & 42.85 & 49.03 & 0.00 \\
Studio 256 & Pool & 90.15 & TV3 & 88.62 & 90.15 & 0.00 \\
Studio 1024 & Pool & 99.55 & KT1 & 99.55 & 99.55 & 0.00 \\
Desktop 64 & Pool & 55.23 & TV2 & 48.15 & 55.23 & 0.00 \\
Desktop 256 & Pool & 97.08 & KT1 & 95.00 & 97.08 & 0.00 \\
Desktop 1024 & Pool & 99.80 & C$^{*}$ & 100.00 & 99.80 & 0.20 \\
Editor 64 & Pool & 55.04 & TV2 & 47.05 & 55.04 & 0.00 \\
Editor 256 & Pool & 89.05 & TV3 & 86.42 & 89.05 & 0.00 \\
Editor 1024 & Pool & 90.55 & KT0 & 92.50 & 90.55 & 1.95 \\
\addlinespace[3.4pt]
NumPy aligned 512 & TV5 & 99.85 & TV2 & 99.95 & 99.80 & 0.10 \\
NumPy aligned 2048 & TV5 & 100.00 & C$^{*}$ & 100.00 & 100.00 & 0.00 \\
NumPy distant 512 & TV5 & 47.42 & KT2 & 48.85 & 44.23 & 1.43 \\
NumPy distant 2048 & TV5 & 74.13 & TV5 & 74.13 & 68.00 & 0.00 \\
\addlinespace[3.4pt]
Projects 512 & KT2 & 84.60 & TV5 & 86.27 & 81.95 & 1.67 \\
Projects 2048 & KT2 & 99.85 & C & 99.95 & 99.65 & 0.10 \\
\midrule\textbf{Mean} & & \textbf{79.78} & & \textbf{79.39} & \textbf{79.52} & \textbf{0.99}\\\bottomrule
\end{tabular*}}
\endgroup
\tc{The accuracy columns (\%) follow the fixed choice and the best individual, respectively. Pool is the accuracy of the average ranking. The gap is the larger of the individual and pooled accuracies minus the fixed rule's. A star marks one of several tied individuals. Orange marks a loss above two points. Lengths count retained letters. We round after all calculations.}

\side{Images}We matched Noto Sans Regular to Noto Serif Regular by Unicode code point. There were 73 Balinese, 53 Grantha and 76 Myanmar classes. We matched Inkscape Dash to Tango (331 icons) and GIMP Default to Legacy (98) by file stem, dropping the symbolic suffix. The filter removed one blank, 45 duplicate pairs, two pairs with identical masks and four pairs with a previously used mask across the icon sets. We used the alpha channel of 128-pixel renders.

\side{Language and message sources}Studio, Desktop and Editor respectively paired Kdenlive with Blender, Xfce settings with its terminal and GtkSourceView with KTextWidgets. Each pair used ten languages. Projects used two disjoint halves of the English keys of each of ten French translation catalogs. We shuffled entries before drawing windows. The plan lists every language and application.

\side{Code}We matched 54 changed NumPy files by relative path across releases 2.2.4 and 2.3.5, requiring 8,192 normalized letters in each version and excluding tests and benchmarks. Aligned windows share a fractional start. Distant windows come independently from the first 40\% of the earlier file and last 40\% of the later file. Dropping 489 identical windows, all aligned, gave 79.77\% versus 80.77\% in hindsight. The gap remained 0.99 points.

\side{Exploratory change after test III}After seeing the GIMP loss, we tried averaging ranks for both icon collections as well as for language. Keeping the other choices fixed gave 80.25\% accuracy at 6.65 scores per candidate. The mean gap fell to 0.52 points and the largest to 2.50. Nineteen settings were within two points. Testing this alternative requires fresh data. The primary rule and its confidence bound remain unchanged.
\pg
\supphead{3}{Stress tests and checks against hindsight}
\label{ap:valstress}
\tab[9.9]{\begin{tabular*}{\linewidth}{@{\extracolsep{\fill}}llrlrrr@{}}\toprule
\textbf{Source / length}&\textbf{Rule}&\textbf{Acc.}&\textbf{Top single}&\textbf{Acc.}&\textbf{Pool}&\textbf{Gap}\\\midrule
Hiragana & Edges & 98.65 & Edges & 98.65 & 98.50 & 0.00 \\
Hangul & Edges & 94.40 & Edges & 94.40 & 82.92 & 0.00 \\
Han & Edges & 99.70 & Norm & 99.95 & 99.53 & 0.25 \\
\addlinespace[3.4pt]
Names 64 & Pool & 25.99 & KT1 & 23.95 & 25.99 & 0.00 \\
Names 256 & Pool & 46.12 & KT2 & 45.05 & 46.12 & 0.00 \\
Names 1024 & Pool & 75.80 & KT2 & 83.85 & 75.80 & \warn{8.05} \\
\addlinespace[3.4pt]
SciPy aligned 512 & TV5 & 95.30 & TV5 & 95.30 & 93.88 & 0.00 \\
SciPy aligned 2048 & TV5 & 99.45 & TV5 & 99.45 & 98.68 & 0.00 \\
SciPy distant 512 & TV5 & 54.95 & TV5 & 54.95 & 48.13 & 0.00 \\
SciPy distant 2048 & TV5 & 81.65 & TV5 & 81.65 & 73.95 & 0.00 \\
Pygments aligned 512 & TV5 & 97.41 & C & 97.93 & 97.45 & 0.52 \\
Pygments aligned 2048 & TV5 & 99.60 & TV8 & 99.75 & 99.55 & 0.15 \\
Pygments distant 512 & TV5 & 35.91 & TV5 & 35.91 & 32.73 & 0.00 \\
Pygments distant 2048 & TV5 & 59.49 & TV5 & 59.49 & 52.45 & 0.00 \\
\midrule\textbf{Mean} & & \textbf{76.03} & & \textbf{76.45} & \textbf{73.26} & \textbf{0.64}\\\bottomrule
\end{tabular*}}
\tc{The 14 additional settings use the same conventions as V2. The rule matched the best accuracy in ten and was within two points in thirteen. With individual choices throughout, accuracy was 75.40\%. Always pooling scored 73.26\%. The upper bound on the gap for this secondary panel was 1.83 points.}

\side{Changed materials}We matched Noto Sans CJK to Noto Serif CJK on 91 Hiragana, 256 Hangul and 256 Han symbols. The Names task pairs translations of ISO country names with translations of language names, in the same ten languages as Studio. We applied the NumPy protocol to SciPy 1.15.3 and 1.17.0 (157 files) and Pygments 2.18.0 and 2.21.0 (71). The plan and code specify ranges, package roots and seeds.

\subsection*{Three checks on the primary result}
\textbf{\color{ink}Who can combine?}\enspace If only individual methods compete for the benchmark, their best average is 79.39\%. The fixed rule beats this by 0.38 points because it can also use the pool. Allowing both sides the same choices raises the benchmark to 80.77\%. There is no query-specific use of answer labels in either benchmark.

\textbf{\color{ink}How much did hindsight help?}\enspace We selected the highest-scoring method on 100 labeled draws per setting, scored it on the other 100 and then reversed the halves. Ties favor the first entry in the menu with the pool last. This procedure scored 80.67\%, 0.90 points above the fixed rule. It requires additional labeled data and estimates the benefit of selection on these same sources.

\side{Changing the weights}With the five families weighted equally, accuracy was 77.79\% versus 79.39\% for the expanded benchmark, a gap of 1.60 points with an upper bound of 2.82. The rule and the full pool then require 3.2 and 10.4 individual scores per candidate on average.

\side{Reproduction}All 37,600 first-draw scores from the reader kit agreed with the batch scores within $10^{-8}$ across the 34 settings. Both use the same image routines. A separate sorted-rank implementation reproduced every accuracy over 820,000 method decisions. In \texttt{anc/validation}, run \texttt{python analysis/report.py} to regenerate the tables and \texttt{python sensitivity.py} for the retrospective checks. Rebuilding the inputs requires the original resources.
\pg

\section{Design of tests I and II}\label{ap:protocol}
\subsection{Observations and fixed comparisons}
\tab[9.6]{\spread{lccccc}\toprule
Test & Character & Icon & Language & Module & Project\\\midrule
I & Edges & NormLocal & TV2 & C & C\\
II & Edges & Edges & TV3 & TV5 & KT2\\\bottomrule\done}
\tc{Choices fixed before scoring each panel. NormLocal is local matching on standardized ink.\label{tab:policy}}
 For test II we chose the highest mean individual observer per family on I, weighting settings equally. Each plan was recorded internally before scoring its own test. We checked availability and size first. Earlier labeled studies informed I. The original plans call I and II panels A and B.

\side{Images}Render a single code point at 32 pixels or take a rasterized icon's opacity. Trim blank borders, preserve aspect ratio and fit within a centered $26\times26$ box in a $32\times32$ image. Retain byte intensities. Pair supported symbols by code point and Adwaita symbolic icons with Breeze by base name. Keep the first nonblank pair in sorted order for each distinct mask on both sides. Each episode samples ten different classes. Use raw compression on row-major bytes, local matching and transport on raw and standardized ink, two blurred intensity cosines and one oriented gradient cosine. \sref{ap:features} gives the geometry. No specialist features enter these panels.

\side{Sequences}Case-fold, apply NFKD and retain letters a--z. Sample contiguous windows. Each string has 12 observers. The first eight are raw level-9 DEFLATE, local matching and transport on letters, three conditional coding comparisons (\sref{ap:features}) and transport on adjacent pairs and triples. The next four compare distributions of all overlapping 5-, 8-, 16- and 32-letter groups by total variation.

For language recognition we shuffle the nonempty changed translations once per source and language and sample independently across applications. For project recognition use the original English message keys of length 1 to 240 in French catalogs, deduplicated, shuffled and split by entry into disjoint halves within project. For Python 3.12 and 3.13 take same-path files differing in original bytes with at least 8,192 retained letters each. Corresponding windows use the same fractional position among valid starts. Distant windows are independent within their respective sections. File names are unavailable to the classifiers. Identifying words can remain.

\subsection{Evaluation}
Each condition contains 200 independently sampled ten-way episodes. Reference and query orders are independently permuted. A query can affect only its own prediction. We regenerated a single query per condition in isolation and checked the scores against batched evaluation. Ties within $10^{-10}$ score units split credit equally. Mean ranks were evaluated separately.

The 41 real-resource conditions yield 82,000 decisions. Resources can recur across episodes and lengths. The six synthetic and boundary runs add 12,000 decisions, partly paired by design. We exclude these from the two primary panel means. 
\side{Boundary control}For the order test we sampled 64 words without replacement over a--y, used z as separator and permuted the 64 word-plus-separator blocks. Permuting groups of eight blocks preserves long runs. A pre-score amendment added a leading separator of 16 z's because a missing left boundary exposes the first word. We verified all 16-gram counts and common suffixes. In the literal unpadded version, compression and 32-letter transport still scored 100\%, while the best of the other original seven comparisons rose to 20.82\%.
\pg

\section{Results for each setting in tests I and II}\label{ap:ledger}
\begingroup
\setlength{\tabcolsep}{2.4pt}\renewcommand{\arraystretch}{1.10}
\tab[8.85]{\spread{lrrrl@{\hspace{12pt}}lrrrl}\toprule
\multicolumn{5}{@{}l}{\sffamily\bfseries\color{sea}I\quad Initial choices}&\multicolumn{5}{l}{\sffamily\bfseries\color{sea}II\quad Choices transferred from I}\\
\cmidrule(r){1-5}\cmidrule(l){6-10}
Condition&Rule&Best&Loss&Winner&Condition&Rule&Best&Loss&Winner\\\midrule

Arabic & 90.00 & 90.00 & 0.00 & Edges & Arrows & 97.75 & 97.75 & 0.00 & Edges\\
Tifinagh & 100.00 & 100.00 & 0.00 & All & Shapes & 90.05 & 90.30 & 0.25 & Pixels\\
Math & 98.55 & 98.55 & 0.00 & Edges & Dingbats & 95.20 & 95.20 & 0.00 & Edges\\
\addlinespace[4pt]
actions & 41.20 & 49.45 & \textbf{\color{rust}8.25} & Edges & places & 51.00 & 52.85 & 1.85 & Raw local\\
devices & 40.18 & 49.45 & \textbf{\color{rust}9.28} & W & mimetypes & 30.70 & 43.20 & \textbf{\color{rust}12.50} & W\\
status & 40.68 & 43.55 & \textbf{\color{rust}2.88} & Edges & Excluded & --- & --- & --- & ---\\
\addlinespace[4pt]
Git64 & 47.31 & 47.31 & 0.00 & T2 & Window64 & 43.04 & 44.10 & 1.06 & K1\\
Git256 & 86.68 & 88.94 & \textbf{\color{rust}2.27} & T3 & Window256 & 88.08 & 88.08 & 0.00 & T3\\
Git1024 & 99.23 & 99.95 & 0.73 & T3 & Window1024 & 100.00 & 100.00 & 0.00 & K2/T3\\
\addlinespace[4pt]
Exiv64 & 35.04 & 35.73 & 0.69 & T3 & Graphics64 & 53.49 & 54.81 & 1.32 & T2\\
Exiv256 & 75.00 & 79.13 & \textbf{\color{rust}4.13} & T3 & Graphics256 & 96.89 & 96.89 & 0.00 & T3\\
Exiv1024 & 98.43 & 99.20 & 0.78 & K2 & Graphics1024 & 100.00 & 100.00 & 0.00 & Tie\\
\addlinespace[4pt]
Pix64 & 40.73 & 42.91 & \textbf{\color{rust}2.19} & T3 & System64 & 38.04 & 41.80 & \textbf{\color{rust}3.76} & K1\\
Pix256 & 85.35 & 90.78 & \textbf{\color{rust}5.43} & T3 & System256 & 79.59 & 79.59 & 0.00 & T3\\
Pix1024 & 98.55 & 100.00 & 1.45 & T5 & System1024 & 95.78 & 97.70 & 1.93 & K1\\
\addlinespace[4pt]
Aligned512 & 95.72 & 96.65 & 0.93 & K2 & Aligned512 & 99.35 & 99.35 & 0.00 & T5\\
Aligned2048 & 99.85 & 99.85 & 0.00 & C/K2 & Aligned2048 & 99.90 & 99.95 & 0.05 & C\\
\addlinespace[4pt]
Distant512 & 45.17 & 54.35 & \textbf{\color{rust}9.18} & K2 & Distant512 & 50.38 & 50.38 & 0.00 & T5\\
Distant2048 & 74.10 & 81.03 & \textbf{\color{rust}6.93} & T5 & Distant2048 & 73.78 & 73.78 & 0.00 & T5\\
\addlinespace[4pt]
Messages512 & 79.30 & 81.05 & 1.75 & K2 & Messages512 & 95.60 & 95.63 & 0.03 & T5\\
Messages2048 & 97.28 & 98.50 & 1.23 & K2 & Messages2048 & 100.00 & 100.00 & 0.00 & Tie\\
\midrule
Mean&74.68&77.45&2.77&&Mean&78.93&80.07&1.14&\\\bottomrule\done}
\endgroup
\tc{Accuracies (\%) and losses in points before rounding. Orange indicates a loss above two. T$k$ is unit-cost transport on $k$-letter groups and K$k$ denotes order-$k$ coding. C is DEFLATE and W is balanced raw ink transport. Pixels denotes rescaled blurred intensity cosine. All denotes an eight-way tie and Tie a multiway tie including the transferred observer. Suffixes denote letters per example. Rows pair task families for space, with different resources on each side.\label{tab:ledger}}

\side{Images}Panel I used 37 Arabic letters, 57 Tifinagh letters and 256 math symbols. The font pairs were Noto Naskh and Kufi, Noto Sans Tifinagh and its SIL variant, and STIXGeneral and DejaVu Sans. Panel II used 99 arrows in DejaVu Serif and Noto Sans Math, plus 96 shapes and 125 dingbats in DejaVu Sans Mono and Noto Sans Symbols2. The icon groups had 100, 21 and 31 eligible pairs in I and 12 and 16 in II. Only five distinct emoticon pairs remained after filtering. We excluded that group before scoring under the ten-class rule, without replacement.

\side{Sensitivity}All Tifinagh masks were identical across faces. Retaining this planned condition makes the primary comparison reproducible. Omitting it raises mean loss from 2.77 to 2.90. Omitting the one identical action icon changes that loss from 8.25 to 8.36. Excluding 34 identical long aligned windows in II leaves the compression lead over five-grams at 0.051 points.

\side{Text}Language pairs used Git to GTK, Exiv2 to GEGL and GDK-Pixbuf to GTK in I. In II they used Xfwm to Xfce session messages, GIMP scripting to library messages and GLib networking to accessibility messages. Each pair had ten languages. We used 63 top-level Python modules in I and 49 files one directory deeper in II. The two English project tests used ten distinct projects each. The accompanying plans list all languages and applications.
\pg

\section{Loss, transfer and inference}\label{ap:price}
\subsection{The restriction to a family}
For condition $c$ with weight $w_c>0$ and $\sum_c w_c=1$, let $a_{cj}$ be observer $j$'s accuracy. Family $g$ has mass $w_g=\sum_{c\in g}w_c$ and within-family mean $\mu_{gj}=\sum_{c\in g}w_c a_{cj}/w_g$. Within a family the same menu is available. Then
\[
 O=\sum_c w_c\max_j a_{cj},\qquad F=\sum_g w_g\max_j\mu_{gj},\qquad
 P=\sum_g w_g\sum_j p_{gj}\mu_{gj}
\]
for family-only choice probabilities $p_{gj}$. Since a convex combination cannot exceed its largest term, $P\le F\le O$. Thus $O-F$ is the exact smallest loss under this restriction. The argument works for a population or a fixed accuracy table. In the latter case the two maxima exploit test labels. A fixed pool can enter the menu as one more observer, as in III. Random selection of one constituent need not yield the pooled ranking.

\side{When a previous choice transfers}Fix one family. Let $u_j$ be development scores, $v_j$ the target scores and $h$ a maximizer of $u_j$. With $b_j=v_j-u_j$, the target loss relative to the best family observer is
\[
 \max_j v_j-v_h=\max_j\{b_j-b_h-(u_h-u_j)\}\le\max_j b_j-\min_j b_j.
\]
The choice remains optimal exactly when no relative change exceeds the corresponding development lead. This follows by subtraction. A common change in difficulty cancels. The formula does not infer future changes from one labeled reference. In the icon family the preferred observer changed from edges to raw local matching. The family choice alone cost 7.10 points on panel II.

\subsection{Uncertainty after comparing several observers}
Let $\widehat d_{cj}$ be the observed difference between observer $j$ and the chosen rule. Our estimate of mean loss is $\widehat R=\sum_c w_c\max_j\widehat d_{cj}$. The error $R-\widehat R$ is at most $\sum_c w_c\max_j(d_{cj}-\widehat d_{cj})$. For each panel we resampled 200 complete episodes with replacement within every condition, keeping methods paired. For 10,000 replicates we computed
\[
 Z^*=\sum_c w_c\max_j\{\widehat d_{cj}-\widehat d^*_{cj}\}.
\]
Adding its 95th percentile to $\widehat R$ gives the prespecified conservative bootstrap upper bound, simultaneous over choices. This is an approximation conditional on the fixed rules and resources. Pairwise intervals use unadjusted percentile limits. Neither procedure resamples task families.

\side{Sensitivity to hindsight}Choosing the best observer on half the episodes of a condition and testing on the other half, then reversing the halves, yielded 77.33\% and 79.93\% on I and II. These comparisons require additional labels. Raw local matching for images and single-letter transport for text gave 64.60\% and 68.22\%. Using edges for all images, pairs below 512 letters and compression otherwise gave 75.23\% and 77.87\%. The latter uses only format and length to select an observer.
\subsection{Controlled changes of sampling density}
Place eight sites equally around the unit circle. Each class receives a random permutation of counts $(1,2,3,4,6,10,16,22)$, giving 64 points. Add independent Gaussian noise with coordinate standard deviation 0.025 to each sample. With fixed sites and persistent class counts, balanced transport scored 100\% and local matching 88.50\%. With site offsets drawn once per class (coordinate standard deviation 0.07) and independent count permutations at each encounter, the scores were 10.75\% and 100\%. Centroid matching and a Gaussian kernel distance also reached 100\% in the first case. These deliberately extreme controls isolate the role of mass.
\pg

\section{Pointwise universality and classification}\label{ap:theory}
All logs are base two unless indicated. Fix a public context $C_0$ before the draw. It may specify a model, alphabet and comparison family. It does not include the realized examples. We work on discrete objects with fixed effective encodings. A valid pair weight can be asymmetric. A small value of $-\log F$ is evidence only relative to its budget of admissible matches at both endpoints.

\subsection{The observer can change with the pair}
For prefix complexity $K$ on a fixed universal machine define
\begin{equation}
 u=K(r\mid q,C_0),\quad v=K(q\mid r,C_0),\quad
 \Emax(q,r)=\max\{u,v\},\qquad U(q,r)=2^{-\Emax(q,r)}. \label{eq:id}
\end{equation}
Call a nonnegative weight $F$ valid if each row and each column sums to at most one. This limits the number of strong matches to any fixed endpoint. It allows asymmetric comparisons.

\theo{1}{Two-way universality}
$U$ is valid. For every uniformly lower semicomputable valid observer $F_f$, described by $f$, and every pair,
\begin{equation}
 \Emax(q,r)\le -\log F_f(q,r)+K(f\mid C_0)+c .\label{eq:univ}
\end{equation}
The machine constant $c$ is the same for all observers and pairs. This is the pointwise coding principle of Bennett et al.\ \cite{bennett,liK,bau} with the cost of naming the observer explicit. Let $T(q,r)$ be the infimum of the full right side, including $c$, over all valid descriptions $f$. The observer can change with the pair. The background $C_0$ is fixed before sampling.

\subsection{From a short explanation to a winning margin}
A rival might also have a short explanation. Let $Y$ be the true index, $T_+=T(Q,r_Y)$, and enumerate the false references as $R_j$ by a fixed convention. Under the sampling law, put
\[
 S=\min_{j\le M-1}\max\{-\log P_j(R_j\mid Q,C_0),-\log P_j(Q\mid R_j,C_0)\},
\]
where $P_j$ is the joint law of $(Q,R_j)$ given $C_0$. Each rival may be surprising in a different direction.

\theo{2}{Discriminative margin and regret}
For $0<\delta<1$, let $a=\log(2(M-1)/\delta)$. With probability at least $1-\delta$,
\begin{equation}
 \min_j \Emax(Q,R_j)-\Emax(Q,r_Y)\ \ge\ S-T_+-a .\label{eq:margin}
\end{equation}
Writing $R$ for misclassification risk, the minimum-distance rule satisfies, for any comparator $g$,
\[
 R(U)-R(g)\le\delta+\Pr\{g\text{ correct},\ S-T_+\le a\}.
\]
This includes the Bayes rule. A short description helps when the closest rival still costs more. Only the analysis needs the sampling law. No independence between rivals is needed. \sref{ap:proof} gives both proofs and the limits of the guarantee.

\side{Interpretation}For ten classes the allowance at $\delta=0.05$ is 8.49 bits. A true pair might be cheap to describe through shape on one trial and through color on another. We pay to name the successful observer for that pair. No single observer has to explain an entire class, and no single direction has to expose every rival.
\side{Three different commitments}Choosing a single observer before a task incurs the accuracy loss in \sref{ap:price}. Explaining a fixed winner to all rivals can instead cost extra features (\sref{ap:lists}) or a longer program (\sref{ap:program}). These are different units. The latter two analyses concern the certification of a decision, even when that decision is wrong.
\pg

\section{Two-way universality, margins and risk}\label{ap:proof}
\subsection{What validity means}
Hold one endpoint fixed and draw the other from any discrete distribution with all atoms at most $2^{-h}$, for real $h\ge0$. Either direction is allowed, including mixtures. A weight $F$ satisfies $\EE[2^hF]\le1$ for every such experiment if and only if
\[
 \sum_r F(q,r)\le1\quad\text{for each }q,\qquad \sum_q F(q,r)\le1\quad\text{for each }r.
\]
The atom bound proves sufficiency. For necessity, fix an endpoint and sample uniformly among $N$ partners. At $h=\log N$ the expectation equals the sum over these partners. Take the supremum over finite subsets and repeat from the other endpoint.

\side{Proof of Theorem 1}For fixed $q,C_0$, the quantities $2^{-K(r\mid q,C_0)}$ sum to at most one by the prefix inequality. The reverse statement holds for fixed $r,C_0$. Their minimum $U$ obeys both. Each row of $F_f$ is a lower semicomputable conditional semimeasure. The coding theorem \cite{liK} gives
\[
 K(r\mid q,C_0)\le K(f\mid C_0)-\log F_f(q,r)+O(1).
\]
A decoder first reads a shortest description of the observer and then a code for the partner. One may uniformly cap increasing approximations at unit mass to handle invalid descriptions. Coding columns gives the other direction with a common constant. Taking the maximum proves~\eqref{eq:univ}. A zero weight has infinite cost. \q

\subsection{From coding to classification}
\side{Proof of Theorem 2}Condition on $Q,C_0$. The expectation of $U(Q,R_j)/P_j(R_j\mid Q,C_0)$ is a row sum over the conditional support, at most one. Conditioning instead on $R_j,C_0$ gives the corresponding reverse inequality. By Markov's inequality and a union bound, all $2(M-1)$ ratios are at most $2^a$ except on a set of probability at most $\delta$. Thus simultaneously
\[
 \Emax(Q,R_j)\ge\max\{-\log P_j(R_j\mid Q,C_0),-\log P_j(Q\mid R_j,C_0)\}-a.
\]
Subtract $\Emax(Q,r_Y)\le T_+$. Outside the exception set, an error requires $S-T_+\le a$. Subtracting the comparator's risk leaves at most the probability that it succeeds while the distance rule errs. This proves the regret bound, counting even an adverse tie as a possible error. \q

For ten classes and $\delta=0.05$, $a=\log 360\approx8.49$ bits. A ten-bit gap $S-T_+$ leaves over 1.50 bits of margin outside the exception set. This statement is joint over draws. Conditioning on having observed a large gap can change the exception probability.

\side{A simpler corollary}Suppose each false pair follows the fixed-endpoint model above at level $h$, with a possibly different direction for each rival. If $\Pr\{T_+>t\}\le\epsilon$, Markov's inequality on each false weight at threshold $2^{-t}$ gives
\begin{equation}
 R(U)\le\epsilon+(M-1)2^{t-h}. \label{eq:risk}
\end{equation}
Both bounds can be vacuous. Universality controls the cost of a good explanation but supplies no population law for competing explanations.
\pg

\section{What can be lost in one direction}\label{ap:sep}
\side{Why the maximum appears}Consider continuous, coordinatewise nondecreasing, positively homogeneous $D$ with $D(t,t)=t$. If $c\,2^{-D(u,v)}$ is valid for a fixed $c>0$ uniformly in public contexts, $D=\max$. Indeed $D\le\max$ by monotonicity. Fix a simple reference and draw a uniform $h$-bit query with $h$ public. Then $u=O(1)$ and $v\le h+O(1)$. If $D(0,1)<1$, continuity and homogeneity give $D(u,v)\le (D(0,1)+o(1))h$, contradicting the column bound as $h$ grows. Reversing the construction forces $D(1,0)=1$ as well. Monotonicity gives equality. Graph-wide normalization is outside this class.

\subsection{Opposite shortcuts}
\theo{S1}{Separation from a common linear weight}
There is a three-class source on which, with probability tending to one, minimum Information Distance is correct and no $\lambda\in[0,1]$ places the truth first, even tied, under $\lambda u+(1-\lambda)v$. The weight can be chosen after inspecting all scores but must be shared across rivals.

\pf Independently draw uniform $m$-bit strings $A,B,Z$, an $s$-bit mask $J$ and a $k$-bit string $D$. Write $B=PT$ with $|T|=k$, let $b=s+k$ and keep $b/m$ strictly between $1/2$ and $1$, bounded away from both endpoints. Public lengths are fixed. For query $(A,B,0^m)$ shuffle these references, shown with leading costs.
\tab[10.1]{\spread{llrr}\toprule
Reference & Three blocks & Forward & Reverse\\\midrule
True & $(A\oplus(0^{m-s}J),PD,0^m)$ & $b$ & $b$\\
Projection & $(A,0^m,0^m)$ & $0$ & $m$\\
Extension & $(A,B,Z)$ & $m$ & $0$\\\bottomrule\done}
The $b$ bits $J$ and $T\oplus D$ suffice in both directions by XOR. The projection leaves $B$ free in reverse and the extension leaves $Z$ free forward. Equation~\eqref{eq:risk} or direct prefix counting bounds error by $O(2^{b-m})$. Conditional on either true endpoint the other is uniform on $2^b$ possibilities, so both true costs are at least $b-a$ except with probability $2^{1-a}$ or less. A rival has weighted cost at most $m\min\{\lambda,1-\lambda\}+O(1)\le m/2+O(1)$. Take $a=(b-m/2)/2$. \q

\side{Finite control}Using raw DEFLATE with the given object as a dictionary at $b/m=3/4$, $s=m/8$ and $m=256,512,1024,2048$, the maximum won all 4,096 trials. Selecting the middle forward cost or the middle reverse cost also won all trials. Indeed, the truth lies in the middle of the leading costs in either direction. The separation in Theorem S1 concerns minimization of a common linear combination. The next result addresses arbitrary rules with more restricted input.

\subsection{An entire list of one-way scores can be uninformative}
Fix $M$ and a direction. Let $n=2Lw$, $d_j=(L+j)w$, $1\le j\le L$, $\ell=\ce{\log L}$ and $|q|=n$ with $K(q\mid C_0)\ge n$. The target has the smallest offered $d_j$. For a forward list give index $j$ and the prefix of $q$ omitting $d_j$ bits. Then $u_j\le\ell+c_0$, while $d_j-\ell-O(1)\le v_j\le d_j+O(1)$ by incompressibility. For a reverse list append to $q$ the index and a $d_j$-bit prefix of $z$, where $K(z\mid q,C_0)\ge n=|z|$. Now $v_j\le c_0$ and $u_j=d_j+O(\ell+1)$ by describing $z$ via the reference and missing suffix.

Choose fixed $L\ge M(\ell+c_0+1)$. By counting, $M$ indices share a cost in the specified direction. Shuffle those references. Given only $q,C_0$ and this constant list, success is $1/M$. The maximum separates them for large $w$. Seeing the references or both costs changes the information available.
\pg

\section{A finite two-way comparison}\label{ap:rule}
\subsection{Why compare in both directions?}
In an earlier study of printed letters and messages, we asked why direction might matter. A thumbnail is easy to make from a photograph. An annotated copy is easy to reduce to the original. Both can be misleading rivals, in opposite directions. \sref{ap:sep} constructs a source where minimizing the larger cost succeeds with high probability and no common linear weighting of the two costs can return the correct class.

\fig[.97]{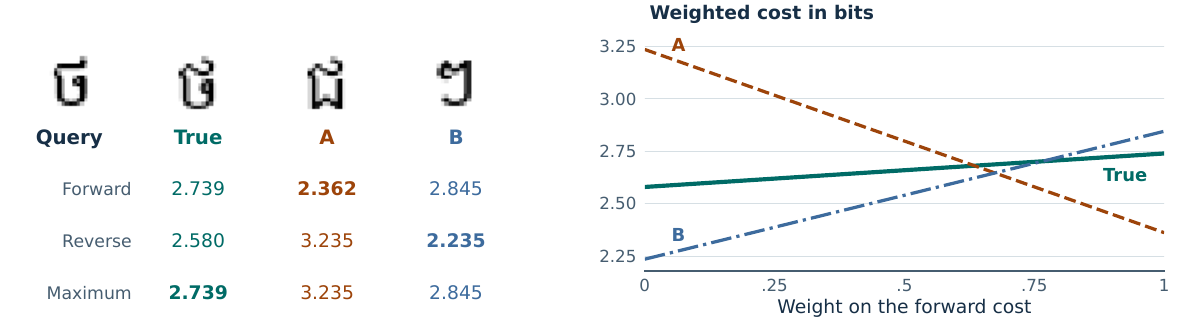}
\fc{A Khmer query and three of its ten alternatives. Bits are finite neighbor costs from the maximum-probability pool in \sref{ap:graph}. A wins forward and B wins in reverse. The true reference minimizes the larger cost. The plot varies a common weight on the forward cost.\label{fig:khmer}}

For the true letter to beat A the forward weight must be at most 0.635, and to beat B it must be at least 0.765. This is a selected case. In 54 of 22,400 original decisions the maximum cost gave the correct class strictly and no common linear weight could even tie it for first. A two-way guarantee and average accuracy answer different questions.

\subsection{Combining general and specialized comparisons}
We construct a graph of the $M$ references and the current query. For each observer $f$, standardize each row of off-diagonal similarities to obtain $z_f(i,j)$ and set
\[
 p_f(j\mid i)=\frac{\exp z_f(i,j)}{\sum_{k\ne i}\exp z_f(i,k)} .
\]
A forward probability asks how well $r$ matches $q$ among all references. Its reverse asks how well $q$ matches $r$ among the other vertices. A reference that resembles many alternatives can lose some of its apparent advantage.

Let $\bar p$ average the eight original observers in \sref{ap:features}. Let $\mathcal B$ contain the specialized comparisons for the input type. Define
\begin{equation}
 A_i=\sqrt{\bar p(i\mid q)\bar p(q\mid i)},\quad
 B_i=\left[\prod_{f\in\mathcal B}p_f(i\mid q)p_f(q\mid i)\right]^{1/(2|\mathcal B|)},
 \qquad H_i=\sqrt{A_iB_i}. \label{eq:rule}
\end{equation}
Return the class with largest $H_i$. The same groups and weights apply to every query of that type. The rule is a logarithmic opinion pool \cite{heskes}. It minimizes the worst change in each pairwise log margin between the two groups (\sref{ap:stability}).

The table of scores supplies context for a finite neighbor code. A common normalization preserves every ranking and enforces the two validity constraints. The construction does not compute unrestricted Information Distance. \sref{ap:graph} gives the coding guarantee.
\pg

\section{Finite codes and accidental matches}\label{ap:graph}
\subsection{One degree controls two costs}
Let $G$ be a nonempty finite bipartite graph of accepted pairs with tagged endpoints and maximum degree $\Delta$ taken over both sides. For integer $h\ge0$ with at least $2^h$ vertices on each side, the experiment in \sref{ap:proof} satisfies
\[
 \sup\Pr\{(q,r)\in G\}=\min(1,\Delta 2^{-h}),\qquad
 L_{\rm both}(G)=\ce{\log\Delta}.
\]
The first upper bound follows by counting neighbors. At a vertex of highest degree sample uniformly over $2^h$ partners, including as many neighbors as possible. This attains it. The second expression is the least fixed word length that identifies either partner given the other and $G$. At least $\Delta$ words are needed. Pad the sides to equal size and add edges, allowing multiplicities, until all degrees are $\Delta$. Repeatedly remove perfect matchings by Hall's theorem. The $\Delta$ colors identify both ways \cite{kimura}.

Let $\Ebi$ be the least length of a single prefix program converting either tagged object to the other. If $p$ prints $G$ given $C_0$, a canonical coloring yields
\[
 \Emax(q,r)\le \Ebi(q,r\mid C_0)+O(1)\le |p|+\ce{\log\Delta}+O(1)
\]
on accepted pairs. This construction does not assume a constant gap between $\Ebi$ and $\Emax$ in general \cite{bau}.

\subsection{The finite comparison used for Figure~\ref{fig:khmer}}
Set $P(j\mid i)=\max_f p_f(j\mid i)/\sum_{k\ne i}\max_f p_f(k\mid i)$ over the eight original views. Define $u'=-\log P(r\mid q)$, $v'=-\log P(q\mid r)$ and $\wh E=\max(u',v')$. Each denominator is at most eight. Both this pool and $\bar p$ retain every directional probability within three bits. The maximizing observers may differ. The weight $2^{-\wh E}$ is valid on the graph since it is bounded by both directional probabilities.

\tab[10.05]{\spread{lrrrr}\toprule
Original panel, accuracy (\%) & Forward & Reverse & Mean cost & Maximum cost\\\midrule
Normalized maximum $P$ &81.68&78.82&84.66&84.34\\
Mean probability $\bar p$ &87.60&83.92&88.17&87.58\\\bottomrule\done}
\tc{The same 22,400 decisions with different observer and direction rules. The mean cost under $\bar p$ is the baseline $A$. The larger cost under $P$ beats forward by 2.66 points but trails the mean by 0.32 points $[-0.58,-0.06]$.}

For a symmetric valid weight $W$, an undirected edge can be assigned one prefix word of length $\ce{-\log W_e}+1$ decoded at both ends. Assign words shortest first. Earlier incident words exclude strictly less than half the available words at each endpoint, since the current positive edge still contributes to the sum. Some word remains. For $2^{-\wh E}$ this worked on all $2{,}464{,}000$ edges in the original and an earlier development panel. On original true pairs the common word averaged 3.62 bits. Two separately rounded codes took 4.97 bits in total.

\brief{These codes identify vertices given the table. In a ten-neighbor replacement experiment $h\le\log 10$. A standardized row has maximum at most 3. Jensen's inequality bounds each softmax probability by $1/(1+9e^{-10/3})$. Even with $\epsilon=0$, equation~\eqref{eq:risk} then exceeds one for any threshold covering a true edge of the maximum rule.}
\pg

\section{Preserving the margin at minimum cost}\label{ap:stability}
\subsection{A guarantee that needs no probability model}
Let $A_i,B_i>0$ be two scores on the edges incident to query $q$. Define $H$ by~\eqref{eq:rule} and $d$ by~\eqref{eq:spread}. Recall $m_F(i,j)=\log(F_i/F_j)$ and define $m_F(Y)=\min_{j\ne Y}m_F(Y,j)$.

\theo{S2}{Margin preservation}
For every pair $(i,j)$ the midpoint rule minimizes the larger of the two absolute deviations from $m_A(i,j)$ and $m_B(i,j)$. It achieves all these minima simultaneously. The largest of these minima is $d$. For any selector $g$ returning a winning class under either view,
\begin{equation}
 R(H)-R(g)\le\Pr\{g\text{ correct},\ \max(m_A(Y),m_B(Y))\le d\}. \label{eq:regretH}
\end{equation}

\pf The midpoint of two numbers uniquely minimizes the maximum departure from either one. Here $m_H=(m_A+m_B)/2$. The largest pairwise discrepancy between $A$ and $B$ is the range of $\log(A_i/B_i)$. Thus each margin moves by at most $d$. If either observer places the truth ahead of all rivals by more than $d$, $H$ is correct. Excess risk is at most the probability that $g$ succeeds and $H$ fails. Conversely if $G_H>d$, both original observers choose the same winner as $H$. \q

This is a worst-case margin result. Minimizing the largest distortion of margins need not minimize classification error. Even a unanimous decision can be wrong.

\subsection{Price of retaining pointwise coverage}
Extend $A$ to symmetric edge weights on the entire graph and divide by their maximum incident sum, so that $\max_v\sum_{e\ni v}A_e=1$. This does not change any margin. We require a symmetric valid $V$ retaining every midpoint margin at the query and satisfying $V_e\ge2^{-b}A_e$ on \emph{all} edges. On edges away from the query put $L_e=A_e$. Set
\[
 L_{qi}=H_i\max_j(A_{qj}/H_j),\qquad
 \boxed{\quad b_*=\log\max_v\sum_{e\ni v}L_e.\quad}
\]
\prop{S1}{Exact additional cost}The minimum possible $b$ is $b_*$ and $0\le b_*\le d$.

\pf Preserving all ratios forces the incident weights of $2^bV$ to be proportional to $H$. Dominating $A$ forces the multiplier to be at least $\max_j A_{qj}/H_j$. Therefore $2^bV\ge L$ everywhere. Its largest incident sum is at most $2^b$. Conversely $V=2^{-b_*}L$ works. Since $\log(H_i/A_i)=\tfrac12\log(B_i/A_i)$, the ratio $L_e/A_e$ lies in $[1,2^d]$. \q

Let $Z$ be the original maximum incident sum before normalizing $A$. Each original observer $f$ has $A_{ij}\ge\sqrt{p_f(j\mid i)p_f(i\mid j)}/(8Z)$ after normalization. Thus $V$ retains its pair score within $\log(8Z)+b_*$ bits. This is a finite analogue of pointwise competition. The claim is about a fixed graph and a designated query. A single $V$ need not serve all possible query vertices simultaneously.

The median $b_*$ on fresh draws was 0.195 bits, the 90th percentile 0.493 bits and the median $d$ was 0.683 bits. Direct linear programs on 126 graphs agreed with the formula to within $10^{-7}$ bit. All 67,200 graphs satisfied the margin implication and the coverage bound $b_*\le d$.

\textbf{\color{ink}How informative is the bound?}\enspace On fresh draws, even allowing a selector to choose whichever of $A$ and $B$ earns more credit after seeing the label gives 91.40\% accuracy. Its advantage over $H$ was 2.07 points. The event on the right of~\eqref{eq:regretH}, enlarged to allow any correct top tie, occurred on 23.55\% of queries. The inequality identifies a set where errors can arise but substantially overestimates the observed loss.
\pg

\section{The price of a common explanation}\label{ap:lists}
\subsection{What must be revealed?}
For a strict winner let $\gamma_{rg}$ be the signed contribution of feature $g$ to the margin against rival $r$, with $\sum_g\gamma_{rg}>0$. The verifier knows the magnitudes. Revealing a list $S$ discloses the signs in its columns. Require a strict win for every completion of the hidden signs, as in sufficient reasons for linear decisions \cite{marques,barcelo}. Some completions may correspond to no physical object. Writing $v_{rg}=\max(0,\gamma_{rg})$, a list works precisely when
\[
 S\in\F_r\quad\Longleftrightarrow\quad
 2\sum_{g\in S}v_{rg}>\sum_g|\gamma_{rg}|.
\]
Indeed the worst completion assigns all concealed contributions adverse signs. Let $k_r=\min_{S\in\F_r}|S|$, obtained by sorting favorable contributions. Define $a=\max_r k_r$, $b=\min_{S\in\cap_r\F_r}|S|$ and $\Delta=b-a$. These count features, before accounting for the cost of naming them.

\theo{S3}{Common list}With $D$ features and $m$ rivals,
\[
 0\le\Delta\le\min\{D,\textstyle\sum_r k_r\}-a\le\min\{D,ma\}-a\le D-\ce{D/m}.
\]
The last bound is sharp. For every finite nonempty family $\mathcal E$ of nonempty finite sets there is an instance with $k_r=2$ and $\Delta=\tau(\mathcal E)-1\ge\nu(\mathcal E)-1$, where $\tau$ is the smallest hitting set size and $\nu$ the maximum number of pairwise disjoint sets.

\pf The union of individual optima suffices. For $a\ge\ce{D/m}$ use $D-a$, and otherwise use $(m-1)a$. For equality with $D,m\ge2$, take $a=\ce{D/m}$ and $m$ successive blocks of size $a$ on a cyclic list of $D$ positions. For each block place $+1$ on it and $-(a-1)$ on one outside feature, with zeros elsewhere. All block entries are required, and the union is the whole list. The cases $D=1$ or $m=1$ are immediate.

For each $E\in\mathcal E$ of size $s$, assign $+s$ to an extra anchor, $+1$ to each member and $-1$ to a second extra feature. The anchor and a member are necessary and sufficient. Thus $b=1+\tau$. All sets of size $\lfloor n/2\rfloor+1$ from $n$ elements intersect pairwise, yet $\tau=\lceil n/2\rceil$. \q

\subsection{Exhaustive check on the actual decision rule}
For~\eqref{eq:rule} take one contribution from $\tfrac12\log A_i$ and one per specialist view, $\log\sqrt{p_f(i\mid q)p_f(q\mid i)}/(2|\mathcal B|)$, differenced against the rival. We enumerated every subset against all nine rivals, declaring margins above $10^{-10}$ bits strict.

\tab[9.95]{\spread{lrrrrrr}\toprule
Fresh draws & Features & Strict & $\Delta=0$ & $\Delta=1$ & $\Delta=2$ & $\Delta=3$\\\midrule
Characters &5&12,794&11,261&1,506&26&1\\
Languages &4&9,600&8,459&1,094&47&0\\\bottomrule\done}
\tc{The full observed distribution. No larger gap occurred. The 2,674 positive gaps constitute 11.94\% of strict decisions. This retrospective price depends on how terms are grouped. The general observer bank counts as one term.}
\side{Naming an optimal list}For a fixed public magnitude table, let $\mathcal B_r$ contain the inclusion-minimal sufficient sets when every sign in row $r$ is favorable. The possible optimal common masks are exactly the distinct unions $\mathcal U=\{\bigcup_r S_r:S_r\in\mathcal B_r\}$. Indeed, trim any optimum to a minimal favorable subset per row. Their union must equal the optimum. Conversely, make only the entries of $S_r$ favorable in row $r$. Their union is forced uniquely. Thus $\ce{\log|\mathcal U|}$ bits are necessary and sufficient in the worst case. For a particular mask $M_S$, $\Ebi(0^D,M_S\mid C_0)=K(M_S\mid C_0)+O(1)$ by XOR and the reverse decoding argument, given $D$.
\pg

\section{The price of a common program}\label{ap:program}
\subsection{Messages before and after a challenge}
Consider a strict winner of the maximum of two costs with verified winning cost $t$. Each rival is defeated by a cost above $t$ in one or both directions. An encoder sees all scores and sends one prefix message. A fixed decoder sees this message and a rival index and must name a decisive direction. It cannot see the scores. A single program can prescribe different answers.

Let $n_F,n_R$ count rivals forcing forward or reverse respectively. The rest allow both. Put $e=\min(n_F,n_R)$, the fewest exceptions to one common direction.

\theo{S4}{Price of commitment}For odd $R$ rivals and integer $0\le a\le(R-1)/2$, the minimum worst-case bit length before the challenge, over all direction tables with $e\le a$, is
\[
 B_{\rm before}(a)=\ce{\log\left(2\sum_{j=0}^a\binom{R}{j}\right)}.
\]
If the challenge is known to the encoder first, one bit is necessary and sufficient.

\pf Complete flexible rows with the majority forced direction, breaking ties arbitrarily. Index the resulting response by its majority and at most $a$ exceptions. Conversely every such string can be forced uniquely by a table with no flexible rows. Distinct forced answers require distinct messages. Kraft's inequality gives the bound. After the challenge either answer can be forced, and the direction itself suffices. \q

\tab[10.1]{\spread{lrrrrr}\toprule
Allowed exceptions $a$ &0&1&2&3&4\\\midrule
Messages &2&20&92&260&512\\
Worst-case bits &1&5&7&9&9\\
Original panel, $e\le a$ &20,898&22,256&22,384&22,392&22,393\\\bottomrule\done}
\tc{All $3^9$ direction tables checked against 512 possible responses. The last row counts strict winners of the normalized maximum rule in \sref{ap:graph}, including errors. Of the 1,495 requiring both directions, 1,358 needed only one exception.}

\subsection{Trading program length for evidence per rival}
Suppose that $n$ rivals have distinct decisive cues specified by an unknown permutation $\pi$. The decoder must propose at most $s$ cues for each rival including its decisive cue. If $s\mid n$, the exact worst-case cost is
\[
 B^*(s)=\ce{\log\!\frac{n!}{(s!)^{n/s}}}.
\]
A message defines an incidence matrix whose perfect matchings are the compatible permutations. Br\'egman's bound \cite{bregman} limits this number to $H_s=(s!)^{n/s}$. Partition rivals into fixed blocks of $s$ and index the unordered image sets of these blocks \cite{perm}. This partitions the permutations into sets of exactly $H_s$ and attains the lower bound. For $n=8$ the costs are $16,12,7,0$ bits at $s=1,2,4,8$, verified over all $8!$ permutations.

Given the protocol, a successful prefix program $p$ and a residual rank describe $\pi$. Hence $|p|\ge K(\pi\mid C_0)-\log H_s-O(1)$ when $C_0$ includes the protocol and dimensions. This prices the information in a response procedure, excluding the computation of scores. It does not establish the semantic correctness of a winner.
\pg

\section{When should mass be conserved?}\label{ap:mass}
\subsection{A geometric condition for agreement}
In~\eqref{eq:local}--\eqref{eq:transport}, let $a_i=\min_j c_{ij}$, $b_j=\min_i c_{ij}$ and $d_{ij}=c_{ij}-(a_i+b_j)/2$. Form a graph $E$ of edges with $d_{ij}=0$, precisely the mutual nearest neighbors including ties. For a set of rows $S$, write $N(S)$ for its neighbors in $E$. If any residual is positive, let $\eta$ be the least positive one. Then
\[
 W-L=\min_{\pi\in\Pi(p,s)}\sum_{ij}\pi_{ij}d_{ij}
      \ \ge\ \eta\max_S [p(S)-s(N(S))].
\]
Every feasible coupling integrates $(a_i+b_j)/2$ to $L$. At most $s(N(S))$ of the mass of $S$ can travel on zero residual edges. This proves the bound. In all cases $W=L$ precisely when the graph carries a feasible coupling. With equal numbers and uniform weights this is equivalent to a perfect matching, by decomposition of a doubly stochastic matrix.

\subsection{An exact reliability threshold}
\fig[.75]{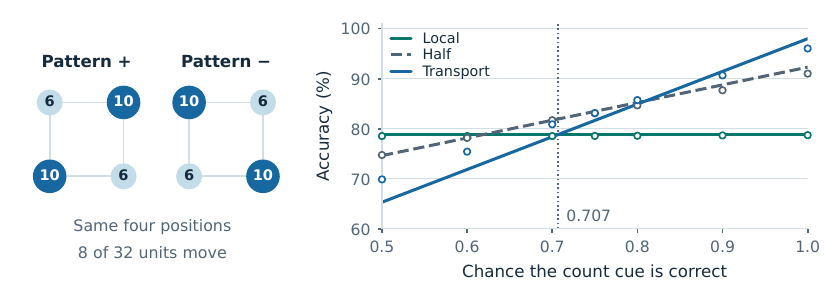}
\fc{A count pattern and a noisy scalar measurement. Curves give exact accuracies. Open circles include independent coordinate jitter. Half is an equal mixture of the two costs. The crossing at 0.707 is specific to these parameters.\label{fig:square}}

With squared Euclidean cost on the unit square plus a third coordinate, class $j\in\{-1,1\}$ has the corresponding counts in Figure~\ref{fig:square} and third coordinate $aj$, $a>0$. Given uniform class $Y$, draw a count pattern $B$ with $\Pr(B=Y\mid Y)=u\in[1/2,1]$ and a mark $t=aY+\sigma Z_0$, $\sigma>0$, with independent standard Gaussian $Z_0$. All four corners occur in every object. Thus the local cost to reference $j$ is $(t-aj)^2$. A different pattern requires moving $8/32$ of the mass by one unit. Hence $W=L+\Delta\ind\{B\ne j\}$, $\Delta=1/4$.

\prop{S2}{Reliability threshold}For cost $(1-\lambda)L+\lambda W$, $0\le\lambda\le1$, put $h=a/\sigma$, $d=\Delta/(4a\sigma)$ and let $\Phi$ denote the standard normal distribution function. Then
\[
 A_\lambda(u)=u\Phi(h+\lambda d)+(1-u)\Phi(h-\lambda d),\qquad
 A_1>A_0\ \Longleftrightarrow\ u>\frac{\Phi(h)-\Phi(h-d)}{\Phi(h+d)-\Phi(h-d)}.
\]
\pf The cost for class $-1$ minus that for $+1$ is $4at+\lambda\Delta B$. Condition on whether $B=Y$ to obtain $A_\lambda$ and compare its endpoints. Differentiating gives the optimal weight $\lambda_*=\min\{1,(2\sigma^2/\Delta)\ln[u/(1-u)]\}$ with its limiting value at $u=1$.\q

We used $a=0.20$, $\sigma=0.25$ and 12,000 common draws per reliability level (seed 8675309). The threshold is 0.7067. At $u=0.70$ the equal mixture achieves 81.69\% analytically, against 78.81\% for local matching and 78.38\% for transport. Jitter adds independent Gaussian noise of standard deviation 0.05 to each coordinate. No universal numerical threshold follows.
\pg

\section{From descriptions to transport and persistence}\label{ap:link}
\subsection{A code for matched parts}
Consider ordered tuples $X,Y$ of $N$ parts. Fix a computable conditional prefix code of length $\ell$. Define
\[
 c^\ell_{ij}=\max\{\ell(x_i\mid y_j),\ell(y_j\mid x_i)\}
\]
and let $W_\ell$ be the transport cost for uniform empirical masses with this ground cost. Then, for public $N$ and code,
\begin{equation}
 \Emax(X,Y)\le\ce{\log(N!)}+N W_\ell+O(1). \label{eq:parts}
\end{equation}
Indeed the transport problem admits an optimal permutation by decomposition of a doubly stochastic matrix. Send its index and concatenate the direction-specific codewords for the matched parts in target order. Given the source and the permutation, each next part can be decoded. The inverse direction uses the inverse permutation. Each direction costs at most the displayed number of bits. The two descriptions need not be identical.

This gives a coding reason to use an assignment when parts must be accounted for in both directions. A nearest-part match may use the same partner repeatedly, leaving a decoder to specify missing partners separately. Equation~\eqref{eq:parts} uses lengths in bits. It does not hold automatically with a squared Euclidean ground cost.

\subsection{What motivates a quadratic ground cost?}
Following Li et al.~\cite{liDiffusion}, take a controlled overdamped process with constant scalar friction $\gamma$, duration $\tau$, regular positive densities and no flux at the boundary or suitable decay at infinity. Under unrestricted ideal control the excess work has action
\[
 \gamma\int_0^\tau\!\int \|v_t(x)\|^2\rho_t(x)\,\dd x\,\dd t,\qquad
 \partial_t\rho_t+\nabla\cdot(\rho_t v_t)=0,\quad \rho_0=\mu,\quad \rho_\tau=\nu .
\]
Rescaling time to $[0,1]$ and using the dynamic formulation of optimal transport \cite{bb,aurell} gives an infimum $\gamma W_2^2(\mu,\nu)/\tau$. This calculation concerns physical cost. In a separate probabilistic model, free isotropic diffusion with coefficient $D$ has a density ratio to zero displacement of $\exp[-\|z\|^2/(4D\tau)]$ for displacement $z$. Its negative log ratio in bits is $\|z\|^2/(4D\tau\ln2)$. Both models favor squared displacements. Neither identifies physical work with Kolmogorov complexity.

\subsection{A check for proposed invariances}
For every proposed operation $T$, connect $x$ to $Tx$ by an undirected edge wherever $T$ is defined. A class labeling that agrees with all references and is invariant under the operations exists exactly when no component contains two differently labeled references. Necessity follows along paths. For sufficiency, assign each component its observed label, or any class if it has none.

For example, label $00$ and $11$ differently. Either coordinate flip alone admits an invariant labeling. Together the two flips give the path $00\to01\to11$, ruling out joint invariance. This test can falsify an assumption without observing a second label in the same class. Failure to find a path in a sampled subgraph cannot establish invariance in the full domain.
\pg

\section{Time-series interventions and replication}\label{ap:series}
The ten datasets come from the UEA archive \cite{uea}. Each episode samples one reference from the training pool and one query from the test pool for each class, with independent permutations of candidate and query orders. Records can recur across the 100 episodes per dataset. We interpolate each channel linearly to 32 equally spaced times including endpoints. A part contains the channel values in their original units with no explicit time coordinate. Ties use the first minimum in the permuted candidate order.

\tab[10.0]{\spread{lrrrrrr}\toprule
&&\multicolumn{2}{c}{Uniform}&\multicolumn{2}{c}{Query only, 3 to 1}&\\
\cmidrule(lr){3-4}\cmidrule(lr){5-6}
Dataset & Classes & Local & Transport & Local & Transport & DTW\\\midrule

JapaneseVowels & 9 & 78.44 & 77.00 & 78.89 & 72.33 & 79.11 \\
Character paths & 20 & 65.85 & 73.25 & 65.25 & 43.50 & 79.40 \\
Articulary words & 25 & 82.32 & 83.28 & 81.20 & 70.60 & 89.40 \\
Handwriting & 26 & 13.08 & 14.38 & 13.19 & 9.73 & 25.23 \\
Epilepsy & 4 & 46.50 & 42.75 & 46.00 & 44.75 & 41.50 \\
EigenWorms & 5 & 33.80 & 30.20 & 34.00 & 30.00 & 27.20 \\
BasicMotions & 4 & 80.00 & 88.75 & 79.50 & 87.25 & 71.75 \\
UWave & 8 & 37.75 & 38.25 & 37.25 & 34.88 & 73.63 \\
PenDigits & 10 & 47.90 & 50.80 & 47.00 & 25.70 & 66.80 \\
Arabic digits & 10 & 38.30 & 44.20 & 38.50 & 36.40 & 59.40 \\
\midrule Mean &  & 52.39 & 54.29 & 52.08 & 45.51 & 61.34 \\
\bottomrule\done}
\tc{Accuracy (\%). Character paths, Articulary words, UWave and Arabic digits denote CharacterTrajectories, ArticularyWordRecognition, UWaveGestureLibrary and SpokenArabicDigits. Dynamic time warping (DTW) uses an unrestricted monotone path on the original sequences without path-length normalization. Its advantage in several datasets illustrates the cost of discarding temporal order.}

\side{Matched mass interventions}A fair coin selects the first or last half of the query. For dispersed weights use a uniform subset of 16 indices. A heavy point has mass $3/64$ and a light point $1/64$. Uniform points have mass $2/64$. Replicating points three, one or two times gives an exact 64-by-64 assignment. Local comparisons use the same masses.

\tab[10.0]{\spread{lrrrr}\toprule
Dispersed indices & Local & Transport & Difference & 95\% interval\\\midrule
Dispersed in query only &52.26&52.56&$+0.30$&$[-0.34,0.96]$\\
Same dispersed indices &52.12&53.71&$+1.59$&$[0.92,2.28]$\\
Complementary indices &51.89&48.50&$-3.39$&$[-4.13,-2.63]$\\\bottomrule\done}
\tc{Accuracy (\%) and gain in percentage points. All series intervals resample entire episodes 20,000 times within datasets. These estimates and Table~\ref{tab:mass} use the same tasks.}

\side{Unused records}For three collections we excluded all identifiers used in earlier studies. No record occurs twice in this replication. The classes are the same \cite{pen,arabic,uea}. Only nine episodes were available for the character paths.

\tab[9.8]{\spread{lrrrrr}\toprule
Dataset & Queries & Uniform gap & Query-only gap & Change & 95\% interval\\\midrule

PenDigits & 2000 & 1.50 & -22.80 & -24.30 & $[-26.80, -21.75]$ \\
Arabic digits & 950 & 7.37 & -0.84 & -8.21 & $[-11.05, -5.47]$ \\
Character paths & 180 & 10.56 & -23.33 & -33.89 & $[-39.44, -28.33]$ \\
\bottomrule\done}
\tc{Replications on 3,130 unused queries. Both gaps are transport minus local accuracy, in percentage points. The interval is for the paired change between the two conditions.}
\pg

\section{Evidence within one example}\label{ap:text}
\subsection{Passage length and letter order}
Parallel Universal Dependencies \cite{pud} supplies 1,000 sentences per language for English, German, French, Spanish, Italian, Portuguese, Swedish, Polish, Finnish and Turkish. Divide the stream into 100 consecutive blocks of ten. Pair blocks 1--50 as references with blocks 51--100 as queries. Retain the first $m$ sentences of each block. For FLORES-200 \cite{flores}, use the first 990 sentences from the development and development-test splits respectively. In each group of ten consecutive sentences form $10/m$ nonoverlapping blocks of $m$ sentences. Use corresponding positions across languages.

We case-fold, apply Unicode NFKD decomposition and concatenate letters a--z. Compression uses raw DEFLATE at level 9. Transport compares normalized counts of single letters. Rank pooling adds candidate midranks. Ties share credit. The bootstrap units are the 50 paired PUD episodes or 99 ten-sentence FLORES groups, preserving all associated languages. Different lengths reuse sentences.

\tab[9.45]{\spread{lrrrrrrrr}\toprule
Corpus & $m$ & Queries & $W$ & $C$ & Pool & Shuffle & Gain & 95\% interval\\\midrule

PUD & 1 & 500 & 44.20 & 28.38 & 40.65 & 25.07 & -3.55 & $[-7.47, 0.65]$ \\
 & 2 & 500 & 69.00 & 51.02 & 63.87 & 35.88 & -5.13 & $[-8.60, -1.70]$ \\
 & 5 & 500 & 90.20 & 87.77 & 93.27 & 51.10 & 3.07 & $[0.57, 5.60]$ \\
 & 10 & 500 & 98.40 & 98.70 & 99.00 & 59.23 & 0.60 & $[-0.20, 1.60]$ \\
\midrule FLORES & 1 & 9900 & 58.52 & 37.53 & 52.63 & 30.98 & -5.89 & $[-6.86, -4.89]$ \\
 & 2 & 4950 & 78.32 & 63.28 & 76.58 & 42.46 & -1.74 & $[-2.98, -0.49]$ \\
 & 5 & 1980 & 95.40 & 92.33 & 95.68 & 53.98 & 0.28 & $[-0.72, 1.30]$ \\
 & 10 & 990 & 99.19 & 99.04 & 99.39 & 60.66 & 0.20 & $[-0.25, 0.71]$ \\
\bottomrule\done}
\tc{Percent correct. Shuffle applies compression after independent within-record letter permutations. Gain compares the rank sum with transport in points. The intervals describe separate lengths.}

On ten-sentence PUD, local matching using single letters scores 53.50\% and transport 98.40\%. Making all present letters equally frequent reduces these to 31.82\% and 32.56\%. Hellinger distance on the original frequencies reaches 98.80\%. Adding a common full-support distribution with weight $\epsilon\in(0,1)$ scales each total variation by $1-\epsilon$ and preserves its ranking, while all single-letter local costs vanish.

\subsection{When can repetition identify a persistent cue?}
Let each of $M$ references contain $d$ aligned parts. At each part, each of three cues assigns its $M$ possible values to the classes by a permutation. An unknown cue $J$ keeps one uniform permutation across parts and future observations. Each incidental cue draws an independent uniform permutation at its first part. With probability $\rho$ it copies it throughout the reference set. Otherwise it draws independently on subsequent parts. Both copying events are independent. Incidental cues restart on future objects.

\prop{S3}{Selecting a persistent cue}The probability $q$ that one incidental cue looks constant, and the best worst-case probability of identifying $J$, are
\[
 q=\rho+(1-\rho)(M!)^{-(d-1)},\qquad
 P^*_{\rm select}=1-q+q^2/3.
\]
\pf A cue survives by copying or by repeated chance agreement. The number $B$ of incidental survivors is binomial with parameters $2,q$. Under a uniform prior on $J$ all survivors have equal likelihood. Hence the optimal average is $\EE[1/(1+B)]=(1-q)^2+q(1-q)+q^2/3$. Uniform choice among survivors achieves it for each $J$. \q

A long example helps only insofar as its parts supply new evidence. If $\rho=1$, selection stays at chance for any length. This model illustrates the limitation of matching halves of a single reference.
\pg

\section{Earlier study of complementary observers}\label{ap:old}
These three panels evaluate the bidirectional rule $H$ from \sref{ap:rule}. Each has eight character and six language conditions. Each condition has 160 ten-way episodes, with ten separately scored queries per episode, giving 22,400 decisions per panel. 

\side{Characters}Match ten letters within one script across Noto Sans and Serif. The original eight observers compare compressed images, ink locations by local matching and transport, three views of pixels or gradients, and rescaled ink locations by local matching and transport. The specialist adds bounding-box dimensions, locally normalized edge orientations under two rescalings, and horizontal and vertical profiles.

\side{Languages}Identify the language of 64, 128 or 256 normalized letters, separately for two groups of ten languages. The original observers use compression, unmatched letter mass, transport on letters, pairs and triples, and three conditional coding scores. The specialist compares square-root counts of letters, pairs and triples downweighting units found in many references.

\side{Evaluation}The first panel uses 18-pixel fonts and GIMP to Inkscape translations. The fresh panel repeats this protocol with fresh random draws, including a new message ordering. A transfer check uses eight other scripts at 22 pixels and GTK to KIO translations. The resources are fixed and can recur. Two earlier labeled panels informed design. We fixed the rule before scoring these three panels. The original baseline was already known.

\tab[10.1]{\spread{lrrrrrr}\toprule
Panel & Original $A$ & Specialist $B$ & Flat pool & $H$ & $H-A$ & 95\% interval\\\midrule
Original &88.17&88.91&89.44&\col{89.69}&$+1.52$&$[1.28,1.78]$\\
Fresh draws &87.93&88.59&89.21&\col{89.33}&$+1.40$&$[1.15,1.66]$\\
\quad Characters &94.66&95.71&96.55&96.66&$+2.01$&$[1.69,2.34]$\\
\quad Languages &78.97&79.09&79.43&79.56&$+0.59$&$[0.20,0.98]$\\
Changed resources &86.85&87.60&87.80&\col{88.00}&$+1.15$&$[0.89,1.41]$\\\bottomrule\done}
\tc{Accuracy (\%) and paired gains in percentage points. Flat pooling applies the baseline rule to all available views. Intervals resample entire episodes within conditions and hold resources fixed.\label{tab:accuracy}}

\fig[.88]{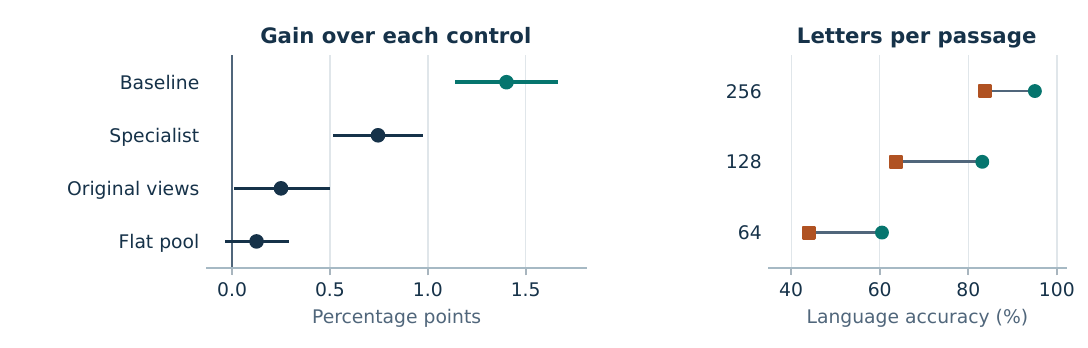}
\fc{Fresh draws. Left, gains of $H$ with paired 95\% intervals. The original-views control recombines only the original eight scores. Right, transport on single letters (squares) and $H$ (circles), averaging both language groups. The number of letters in one example materially changes the task.\label{fig:contrast}}

On fresh draws $H$ increased credit on 570 queries and reduced it on 257 ($p<0.0001$, paired episode sign flips against $A$). Its gain over the flat pool was 0.125 points $[-0.03,0.28]$. These results support the expanded set of views. They leave open whether the particular pooling formula has an accuracy advantage over uniform pooling.
\pg

\section{Choosing before and checking after a query}\label{ap:actions}
\subsection{Choosing a single observer before seeing the query}
On the earlier panels in \sref{ap:old}, split a reference or simulate a plausible change. Which comparison best recognizes its source? For text we match two halves. For characters we modify stroke appearance and proportions. Each test uses the original references alone. We also try a simpler rule based on the acquisition process. Use local matching across typefaces and letter-frequency transport across short translations.

\tab[10.1]{\spread{lrrrrr}\toprule
Condition & Compression & Local & Transport & By family & By check\\\midrule
Fresh characters &32.34&85.54&77.69&85.54&79.59\\
Fresh languages &56.00&49.69&63.75&63.75&60.16\\
Fresh overall &42.48&70.18&71.71&\col{76.20}&71.26\\\midrule
Changed characters &32.53&88.39&82.88&88.39&85.30\\
Changed languages &51.24&52.29&60.79&60.79&57.73\\
Changed overall &40.55&72.92&73.41&\col{76.56}&73.48\\\bottomrule\done}
\tc{Single-method accuracy (\%). This exploratory comparison was specified after examining the fresh panel and before analyzing the changed resources. Both choices precede the query.\label{tab:choice}}

On changed resources, the family rule led the reference check by 3.07 points $[2.66,3.50]$. Reassigning the check's choices randomly within each condition gives 73.48\% in expectation. The check has little evidence of sensitivity to the particular episode. A thickened stroke retains the typeface. Switching fonts can change how parts connect.

\subsection{Flagging a fragile decision after seeing the query}
Write $m_F(i,j)=\log(F_i/F_j)$ and let $G_H$ be the gap between the two largest log scores under $H$. Compute the half-range
\begin{equation}
 d=\tfrac12\left[\max_i\log(A_i/B_i)-\min_i\log(A_i/B_i)\right].
 \label{eq:spread}
\end{equation}
Every pairwise margin under $H$ is within $d$ of both original margins. Hence $G_H>d$ certifies that both views select the same winner. Both views can still be wrong.

\tab[10.15]{\spread{lrrrr}\toprule
Fresh draws & Share with $G_H>d$ & Accuracy there & Other accuracy & By gap alone\\\midrule
Characters &59.50&99.74&92.15&99.75\\
Languages &71.67&91.22&50.07&91.02\\
Combined &64.71&95.70&77.67&96.93\\\bottomrule\done}
\tc{Percentages. The last column is a retrospective control keeping the same number of largest $G_H$ values within each row. This ranking works well but needs other queries to fix the retained count.\label{tab:stable}}

If another observation is available at a cost, the unstable language decisions deserve particular attention. The corresponding glyph decisions are often correct. A deployment policy should reflect the consequences of a mistake in each setting.
\side{Why we expanded the comparisons}In a retrospective audit the acquisition rule in Table~\ref{tab:choice} attained the highest mean in 39 of 42 comparisons across the three earlier panels when confined to the three basic observers. It attained none of the 42 maxima when all eight original observers were available. Using the highest mean individual observer per family on fresh draws selected edges and letter pairs. On changed resources the pair of choices scored 83.34\% against 76.56\% for the basic rule. This analysis motivated the prospective tests. It used evaluation labels from an earlier study.
\pg

\section{Reproducing the earlier comparison}\label{ap:recipe}
\subsection{Which information is available?}
This protocol concerns the three earlier panels only. Two earlier labeled panels, each with 22,400 decisions, informed development. We compared several image normalizations, counts, conditional coding rules and groups of scores on these earlier data. The main comparison $H$ versus $A$ was fixed in an internal plan before scoring $H$ on the original panel, fresh draws or changed resources. This was an internal record, without external registration. The original baseline and resource families were known. We reproduced the original label permutations and all eight score matrices in every condition exactly. The single-observer comparison in Table~\ref{tab:choice} was specified later. The illustrations, coverage, rank controls and explanation analyses are retrospective.

\side{Printed letters}Sample ten Unicode letters without replacement from the intersection of the four available Noto font maps for a script. Assign Sans and Serif randomly to the two sides and choose Regular or Bold independently per side. Center the nonempty ink rectangle in a $32\times32$ array, discarding oversized glyphs. Quantize to integers from 0 to 16. The original and fresh panels use the first eight scripts of Table~\ref{tab:cell}. The other eight scripts appeared in earlier development at a different size.

\side{Translations}Group A is French, Spanish, German, Dutch, Italian, Portuguese, Romanian, Polish, Czech and Swedish. Group B is Danish, Turkish, Indonesian, Catalan, Finnish, Vietnamese, Hungarian, Slovak, Croatian and Slovenian. Shuffle translated, nonempty messages that differ from the key. Concatenate, case-fold, apply NFKD, retain a--z and sample random contiguous substrings. References and queries come from different applications. The catalog pairs are \texttt{gimp30} to \texttt{inkscape} and \texttt{gtk30-properties} to \texttt{kio6}. The language studies in \sref{ap:text} use separate corpora.

\subsection{Scoring an episode}
\side{Step 1}Compute a symmetric similarity table for every view on the references and the single current query. Negate distances. For compression use raw DEFLATE at level 9 on letters or row-major image bytes. Exclude the diagonal. Subtract each row mean and divide by the larger of its population standard deviation and $10^{-10}$. Apply row softmax.

\side{Step 2}Use~\eqref{eq:rule}. For reporting, scores within $10^{-10}$ bits of the best share credit uniformly. Basic distance comparisons use the same tolerance in their own units. Break no ties using label order. For the finite coding audit only, divide each symmetric array by its maximum row sum. This leaves all ratios unchanged.

\side{Step 3}For stability record the top log gap and $d$ in~\eqref{eq:spread}. A stable decision requires a gap exceeding $d+10^{-10}$. The test sees no labels. For scoring only, compare with the index of the paired reference. We randomly permute both sides independently. No single prediction uses another query. We checked two rows in the first episode of each condition by replacing the other nine queries with copies of the selected query.

\side{Cost}The reference comparisons can be cached. With $k$ observers the initial tables take $O(kM^2)$ entries and each query adds $kM$ similarities. Row normalization of the full graph costs $O(kM^2)$ arithmetic per query. For equally weighted clouds of $N$ parts, direct nearest-part search costs $O(N^2)$ for fixed dimension and a dense assignment can use $O(N^3)$ time.
\pg

\section{Feature definitions and decision controls}\label{ap:features}
\subsection{Characters}
For the two geometric comparisons, lay out the pixels in row-major order, form a cumulative sum of ink, and take the locations at the 64 midpoint quantiles of that sum. Repeated occurrences are retained. Apply~\eqref{eq:local} and~\eqref{eq:transport} to these equal masses with squared Euclidean ground cost.

The other five original views are cosine similarities on blurred raw pixels, blurred standardized pixels and oriented edges, plus transport and local matching after standardization. Center each axis at its ink-weighted mean, floor its standard deviation at 0.45 pixels and resample on a $20\times20$ grid with four pixels per standard deviation. Blur pixel views with Gaussian scale 0.85. For edges use a blur of 0.7 and eight positive gradient projections at intervals of $\pi/4$. Square the projections, smooth at scale 1.55, take square roots and subsample by two.

\side{Four specialist views}On the image divided by 16, bound pixels at least 0.25 in intensity, falling back to positive pixels if needed. The first distance is the positive part of the Manhattan difference between log dimensions minus 0.12, using natural logs. For the next two views, resample on a $24\times24$ grid spanning the bounding box or its enclosing square, with 21 steps per span. Use edge scales 0.78 and 1.5. Divide each direction vector by its norm plus 0.06, then use cosine similarity on the flattened array. The fourth distance sums absolute differences between horizontal and vertical scan profiles. Profiles record the positive variation and twice the mean intensity, each divided by peak intensity floored at 0.25, after smoothing at scales 0.7 and 0.5.

\subsection{Languages}
Besides $C,L,W$ on the string or individual letters, the original pool contains total variation on adjacent pairs and triples, and three shared-count scores of orders 0, 1 and 2. For count vectors $a,b$, define
\[
 J_\alpha(a,b)=\sum_i\ln\frac{\Gamma(a_i+b_i+\alpha)\Gamma(\alpha)}
 {\Gamma(a_i+\alpha)\Gamma(b_i+\alpha)} .
\]
For order $j$ subtract the value $J_{13}$ on the length-$j$ context totals from $J_{1/2}$ on the corresponding $(j+1)$-gram counts. This compares shared and separate conditional models using half-count smoothing across 26 letters \cite{kt}. The specialist uses cosine similarities of three vectors, one for each unit length 1 to 3. At unit $g$ the coordinate is
\[
 \sqrt{\operatorname{count}(g)}\,\ln\left(1+\frac{M}{0.5+\operatorname{df}(g)}\right),
\]
where $\operatorname{df}$ counts references containing $g$. It never counts queries.

\subsection{Reference check and controls}
For the check in Table~\ref{tab:choice}, split each string in half. For glyphs use two versions scaled about the ink centroid. The width and height factors are $(0.85,1.10)$ followed by a 0.65-pixel Gaussian, and $(1.15,0.90)$ followed by a $3\times3$ maximum filter. Compare transformed and original versions, or opposite halves, in both directions. Choose the basic method with the highest mean paired recovery, averaging tied choices. The expected accuracy under random reassignment is the dot product of mean selection frequencies and mean method accuracies within each condition.
\pg

\section{Earlier results and coverage by condition}\label{ap:cells}
\tab[9.85]{\spread{lrrr@{\hspace{14pt}}lrrr}\toprule
\multicolumn{4}{c}{Fresh draws} &\multicolumn{4}{c}{Changed resources}\\
\cmidrule(r){1-4}\cmidrule(l){5-8}
Condition & $A$ & Flat & $H$ & Condition & $A$ & Flat & $H$\\\midrule

Gujarati & 96.88 & 97.63 & 97.44 & Armenian & 98.06 & 98.75 & 98.88 \\
Gurmukhi & 96.56 & 97.56 & 97.31 & Bengali & 95.88 & 98.25 & 98.50 \\
Kannada & 97.06 & 98.00 & 97.75 & Devanagari & 97.63 & 98.63 & 98.81 \\
Khmer & 90.06 & 92.56 & 93.00 & Ethiopic & 99.25 & 99.44 & 99.44 \\
Lao & 90.19 & 91.88 & 92.19 & Georgian & 97.44 & 97.56 & 97.25 \\
Malayalam & 98.50 & 99.63 & 99.63 & Hebrew & 86.56 & 90.50 & 91.69 \\
Sinhala & 95.81 & 97.94 & 98.31 & Tamil & 96.88 & 97.81 & 97.81 \\
Telugu & 92.19 & 97.19 & 97.69 & Thai & 80.63 & 81.75 & 82.06 \\
\midrule
A / 64 & 53.88 & 54.56 & 55.13 & A / 64 & 51.06 & 52.25 & 52.38 \\
A / 128 & 78.13 & 79.25 & 80.00 & A / 128 & 76.06 & 76.63 & 76.50 \\
A / 256 & 94.06 & 94.19 & 94.00 & A / 256 & 91.94 & 92.75 & 92.69 \\
B / 64 & 65.25 & 65.81 & 65.88 & B / 64 & 64.44 & 64.88 & 65.94 \\
B / 128 & 86.31 & 86.44 & 86.31 & B / 128 & 84.94 & 84.69 & 84.81 \\
B / 256 & 96.19 & 96.31 & 96.06 & B / 256 & 95.13 & 95.38 & 95.25 \\
\bottomrule\done}
\tc{Percent correct on 1,600 queries per condition. The two sets of scripts are unrelated and shown side by side for space. A and B in the language row labels identify the language group, followed by passage length. Flat uses all views with equal probability weight.\label{tab:cell}}

\side{Variation across tasks}On fresh draws the midpoint improved over $A$ in 11 conditions, tied one and lost two. The largest change was $+5.50$ points on Telugu. On changed resources the largest was $+5.13$ on Hebrew. For Georgian it lost 0.19 points. The original-views control in Figure~\ref{fig:contrast} replaces $B$ by the original oriented-edge view on characters and the geometric pool of the eight original views on text. It reached 89.08\% on fresh draws against 89.33\% for $H$.

\side{Paired inference}For each contrast take the mean credit difference on the ten decisions of an episode. Within each of 14 conditions resample 160 episodes with replacement and average the 14 means. We give the 2.5th and 97.5th percentiles of 10,000 replicates. The primary test of $H$ against $A$ on fresh draws randomly flips each whole episode's sign under paired exchangeability. None of 50,000 draws reached the absolute observed effect, giving a two-sided Monte Carlo value $1/50{,}001$ with the plus-one correction. All other intervals are descriptive, without multiplicity correction. Neither procedure samples new fonts, domains or translation collections.

\side{Coverage versus choice}A task is covered if each query has a strictly correct original observer by direct query-to-reference score. We count a required change only if no one observer even ties for first on the truth in all ten queries. The last column below requires all ten decisions by $H$ to be correct within that subset.

\tab[10.0]{\spread{lrrrr}\toprule
Panel & Tasks & Covered & Change required & Solved by $H$\\\midrule
Original &2,240&1,747&418&128\\
Fresh draws &2,240&1,701&378&86\\
Changed resources &2,240&1,676&417&78\\\bottomrule\done}
\tc{Availability of different correct observers is a retrospective property. It gives the learner no access to the identity of a correct observer. Figure~\ref{fig:lao} uses fresh Lao episode 110, numbering episodes from one.}
\pg

\section{Three comparisons and their limits}\label{ap:formulas}
\subsection{Local matching and balanced transport}
Represent each object by parts with normalized positive weights $p_i$ and $s_j$. Write $c_{ij}\ge 0$ for the cost of matching parts $i$ and $j$. The weighted symmetric Chamfer comparison \cite{wu} in Section~\ref{sec:choose} is
\begin{equation}
 L=\tfrac12\left(\sum_i p_i\min_j c_{ij}+\sum_j s_j\min_i c_{ij}\right).
 \label{eq:local}
\end{equation}
Local matching permits reuse. Weights can still affect its two averages. Balanced transport \cite{ot} requires a nonnegative array $\pi$ whose row and column sums equal $p$ and $s$. For the set $\Pi(p,s)$ of such arrays, the cost is
\begin{equation}
 W=\min_{\pi\in\Pi(p,s)}\sum_{ij}\pi_{ij}c_{ij}.
 \label{eq:transport}
\end{equation}
Squared Euclidean costs give $W_2^2$. For unit cost on unequal symbols, match the common counts first. The remainder costs $1-\sum_i\min(p_i,s_i)=\|p-s\|_1/2$, the total variation distance. The overlap in Table~\ref{tab:code} reports $100\sum_i\min(p_i,s_i)$ on 32-letter groups from the true pair.

\side{Why a ranking changed}Every feasible assignment costs at least each directed minimum in~\eqref{eq:local}. Write $P_i=W_i-L_i\ge0$ for the extra cost against reference $i$. A rival $b$ passes the local winner $a$ under transport exactly when $P_a-P_b>L_b-L_a$. This identifies which penalty changed the decision. \sref{ap:mass} analyzes when it is useful.

\subsection{Compression}
For nonempty strings $q,r$ let $c(x)$ denote the length in bytes of raw level-9 DEFLATE. We use a symmetric version of normalized compression distance \cite{sim,comp},
\[
 C(q,r)=\frac{[c(qr)+c(rq)]/2-\min\{c(q),c(r)\}}{\max\{c(q),c(r)\}} .
\]
Compression savings depend on the compressor and the serialization. The universality theorem for prefix programs gives no bound on the error of this approximation. In \sref{ap:text}, shuffling letters within ten-sentence passages reduced compression accuracy by 39.47 points on PUD and 38.38 on FLORES-200. This tests sensitivity to order. It cannot separate the effect of long phrases from that of shorter spelling patterns.

\subsection{What additional knowledge buys}
For the red square in Section~\ref{sec:conclusion}, let $p$ be the probability of choosing the circle. The error probabilities under the two possible rules are $1-p$ and $p$. The larger is at least one half. No comparison of those references determines which rule to trust.

A measurement model can give a positive guarantee. Suppose every observation is within distance $r$ of its own reference under a metric $D$, and each pair of references is more than $2r$ apart. By the triangle inequality each false reference is more than $r$ away. The nearest reference is correct. We can measure the separations from one example per class. The bound on movement has to come from elsewhere. For quadratic transport use $W_2$, the square root of~\eqref{eq:transport}, when applying this argument.
\pg

\section{What changed the Omniglot decisions?}\label{ap:omni}
\subsection{The 400 decisions behind Figure~\ref{fig:omni} in Section~10.3}
We used the twenty official within-alphabet runs of Lake et al.\ \cite{lake,lakeprogress}. Each supplies twenty labeled images and twenty new drawings. The class with the smallest cost wins. We used no stroke order and no joint assignment of queries to classes. The folder \texttt{anc/omniglot} includes the masks, labels, license and reconstruction code. Figure~\ref{fig:omni} shows the original masks from run 16. Its entries are squared Wasserstein costs, compared within rows.

\side{Reconstruction}From the binary image take 1,536 equally spaced midpoint quantiles of foreground ink in row order. Sort along the axis of greatest range and split into thirds. Repeat with halves five times within the resulting groups. Center the 96 centroids $z_i$ and divide by their root mean squared radius. In the original image compute Gaussian derivatives at width one pixel. Smooth the two squared derivatives and their product at width 2.3 pixels. At each centroid interpolate these three quantities $a,b,c$. Put $v=(b-a,-2c)/(a+b+10^{-10})$. This encodes the local stroke angle modulo a half turn and attenuates uncertain angles. The cost between two portions is
\[
 c_{ij}=\|z_i-z'_j\|^2+\lambda\|v_i-v'_j\|^2,\quad \lambda\in\{0,0.40\}.
\]
With equal weights, solve the minimum-cost one-to-one assignment of portions. Run \texttt{python verify.py} there to reconstruct both transport costs for all 8,000 pairs and compare them with the archived scores. Resampling the twenty runs together across methods 50,000 times gives paired 95\% intervals of $[14.50,25.75]$ points for adding angles to transport and $[-2.00,2.50]$ for replacing local matching by transport at fixed angles. These are exploratory comparisons on the same runs.

\subsection{Changing the weight of ink}
\tab[9.85]{\spread{lrrrrrrr}\toprule
&&\multicolumn{4}{c}{Uniform weights}&\multicolumn{2}{c}{Query weighted 3 to 1}\\
\cmidrule(lr){3-6}\cmidrule(l){7-8}
Dataset &Queries&Local&Transport&Gap&95\% interval&Local&Transport\\\midrule

Omniglot & 400 & 89.00 & 89.25 & 0.25 & $[-2.00, 2.50]$ & 88.50 & 62.00 \\
Fashion-MNIST & 600 & 49.67 & 47.00 & -2.67 & $[-4.67, -0.67]$ & 49.33 & 44.00 \\
PenDigits & 600 & 59.67 & 57.83 & -1.83 & $[-4.33, 0.67]$ & 59.17 & 46.67 \\
Arabic digits & 600 & 35.00 & 35.83 & 0.83 & $[-1.50, 3.17]$ & 34.50 & 12.83 \\
\bottomrule\done}
\tc{Earlier image comparisons \cite{lake,fashion,pen,arabic}. Entries are accuracies (\%). Gaps and intervals compare uniform transport with local matching in points. The three other rows use 60 ten-class tasks each.}

For each query we randomly chose the leftmost or rightmost 48 portions, tripled their weights and normalized the total to one. Reference weights stayed uniform. As a check we repeated both choices on every Omniglot query. Transport got 245 right with the left half heavier and 251 with the right. Local matching got 355 and 354. Both checks reuse the same 400 queries.

\side{Representation versus comparison}With positions alone transport got 277 correct. Adding angles corrected 88 mistakes and introduced eight, for 357 correct. Local matching with angles got 356 correct. Switching to transport corrected 14 mistakes and introduced 13. The small net difference conceals 27 disagreements in correctness.

\side{Scope}Omniglot supplies one example per new class. Bayesian program learning uses additional characters to acquire a model of drawing \cite{lake,lakeprogress}. Our comparison here concerns the effect of changing one component at a time with no fitted model. It does not estimate the value of background training.
\pg

\section{Correcting uneven sampling}\label{ap:repair}\label{ap:raster}
\subsection{When the instrument records a pause}
Table~\ref{tab:mass} changes the weights on fixed points. In this separate test, we changed the time allocated to a randomly chosen half of each query path. Linear interpolation then placed 32 observations along the path, which can remove detail from its less sampled half. The references retained uniform timing. To repair the sampling, compute the cumulative Euclidean length of the observed path and interpolate at equal intervals of that length on both sides \cite{gesture}.

\fig[.82]{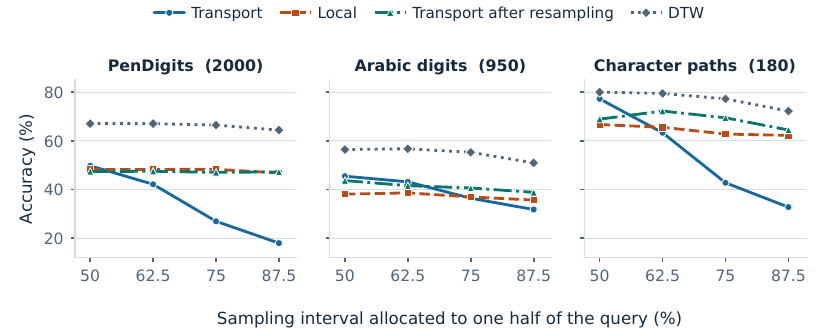}
\fc{Time spent in one half of a path changes from 50\% to 87.5\%. Curves within each dataset use the same underlying records. DTW denotes dynamic time warping.}
\tab[10.1]{\spread{lrrrrrr}\toprule
Dataset & $W$ & $W$ repaired & Gain & 95\% interval & $L$ & $L$ repaired\\\midrule

PenDigits & 26.95 & 47.05 & 20.10 & $[17.65, 22.50]$ & 48.30 & 49.55 \\
Arabic digits & 36.42 & 40.63 & 4.21 & $[1.68, 6.63]$ & 36.95 & 38.11 \\
Character paths & 42.78 & 69.44 & 26.67 & $[22.22, 30.56]$ & 62.78 & 70.56 \\
\bottomrule\done}
\tc{Accuracy at 75\% allocation (\%). Gain compares balanced transport before and after resampling, in points. $L$ denotes local matching. PenDigits, spoken Arabic digits and character paths respectively supply 2,000, 950 and 180 decisions. The paired intervals are from the earlier experiment.}

Resampling helped most on the drawn characters. In speech a pause may itself help identify a sound. The smaller gain on Arabic digits leaves that possibility open. Only the curves and summary measurements survive here. They do not contain the individual time-series trials.

\subsection{Changing the comparison while holding the features fixed}
An earlier set of 23 conditions covered drawings, time series, speech and text represented as binary images. Transport on oriented ink cells beat direct Euclidean comparison in 16 conditions. Against position-only transport it won 19. At fixed position and angle features, it beat local matching eight times, tied twice and lost thirteen times. The choice of comparator changes the conclusion. The folder \texttt{anc/historical} contains the 23 rows of counts and source notes \cite{obc,mnist,fsdd,pud,uci,ucr,uea,lasa,air}. These descriptive comparisons are separate from the prospective tests.
\pg

\section{Choosing a feature before seeing the query}\label{ap:size}
\subsection{Predicting which distinction survives}
One measurement $s_i=f(r_i)$ from each of $M$ classes tells us how far apart their references are. To predict a second measurement, supply a probability law $q_f$ for the change. A signed difference added at a tagged reference or subtracted at a tagged query recovers the other measurement. For a symmetric law on a common lattice, $q_f(z-s_i)$ is a two-way weight on \emph{values}. It describes neither the discarded image detail nor the identity of a class sharing the same value.

\prop{S4}{Choice under a specified model}Put $Q_i(z)=q_f(z-s_i)$ and assume equal class probabilities. Choose the class minimizing $-\log Q_i(z)$. Its expected accuracy for a uniformly drawn pair of distinct classes, and for all $M$ classes, respectively, is
\[
 B_f=\frac12+\frac{1}{2M(M-1)}\sum_{i\ne j}\mathrm{TV}(Q_i,Q_j),\qquad
 D_f=\frac1M\sum_z\max_i Q_i(z).
\]
If the actual laws differ by at most $\epsilon_f$ on average in total variation, either prediction is within $\epsilon_f$ of the corresponding accuracy. If we choose $f$ over $g$ by the relevant prediction, the loss relative to $g$ is at most $\epsilon_f+\epsilon_g$. A predicted lead larger than this guarantees the ordering.

\pf For two classes, sum the larger of their probabilities over all observations and divide by two. This gives $(1+\mathrm{TV})/2$. Average over pairs. For $M$ classes sum the largest weighted probability at each value. For a fixed decision, changing a class law changes its expected credit by at most its total variation. Average over classes and apply the error bound twice. \q

\subsection{A test using height and width alone}
We rendered digits, upper- and lower-case Latin, accented Latin, Greek and Cyrillic in six groups of 800 ten-way tasks. Each used different font families for references and queries at 18 pixels, with upright or italic styles. On a $32\times32$ canvas with intensities 0--16, take the mean bounding span at thresholds 4 and 8. We fixed half-pixel laws $q_H(e)\propto2^{-e^2/2}$ and $q_W(e)\propto2^{-e^2/8}$ during earlier development, with $e$ in pixels. The rule selects one feature for the entire task from its references. It breaks a feature tie in favor of height.

\tab[9.9]{\spread{llrrrr}\toprule
Alternatives & Query size & Height & Width & Selected & Reassigned\\\midrule
Two & Same &67.26&67.79&\col{70.92}&70.09\\
Two & Changed &55.16&60.23&57.95&57.51\\
Ten & Same &20.17&22.41&\col{23.58}&22.46\\
Ten & Changed &12.03&16.65&14.62&14.27\\\bottomrule\done}
\tc{Accuracy (\%). Use $B_f$ for two alternatives, $D_f$ for ten. The two-choice test averages all nine true-versus-rival comparisons per query. Reassigned is the expectation under shuffling choices within each character group. The ten-choice analysis is retrospective. Tied labels split credit.}

The 48,000 original queries include 8,000 capitals (Section~\ref{sec:conclusion}). In the first 400 tasks per group we rendered each query again at 14 or 22 pixels with equal probability. Each of the 24,000 queries kept its references and correct class. The selector could not see which size would arrive. A new observation process can invalidate a noise law. The error allowances in Proposition S4 cannot be estimated from these references alone.
\pg

\section{How much does a first choice cost in bits?}\label{ap:finite}
\subsection{The exact cost of keeping all observers available}
Give the decoder the same score table as the encoder. Each edge links two distinct objects. For observer $f$, form the symmetric weight $R^f_{ij}=\min\{p_f(j\mid i),p_f(i\mid j)\}$ using \sref{ap:rule}. Each row sums to at most one. Let $V_{ij}=\max_f R^f_{ij}$, $s_i=\sum_j V_{ij}$ and $Z=\max_i s_i>0$. We seek a symmetric table $R$ with nonnegative entries and row sums at most one. Its worst excess over the best observer on each pair is $\max_{V_{ij}>0}\log(V_{ij}/R_{ij})$.

\theo{S5}{Price of a decision}Over all such tables, the smallest worst excess is $\log Z$, attained by $R^*=V/Z$. To allow a particular class $y$ to rank first for the query $q$, including a tie, the smallest worst excess is $\log Z_y$, where
\[
 m=\max_i V_{qi},\qquad Z_y=\max\{ Z,\ \max(s_q,s_y)+m-V_{qy}\}.
\]
Thus $\log(Z_y/Z)$ is the exact extra allowance for that answer. There is only one possible winner at minimum cost precisely when only one $y$ has $Z_y=Z$.

\pf Excess at most $b$ requires $2^bR\ge V$ entrywise. The largest row sum forces $2^b\ge Z$. Equality is attainable by normalization. For $y$ to rank first, the entry $2^bR_{qy}$ must be at least $m$, as must its symmetric counterpart. Each affected row sum must increase by at least $m-V_{qy}$. Raising exactly that edge to $m$ in $V$ and dividing by $Z_y$ attains the bound. \q

For $k$ observers, $V\le\sum_f R^f$ gives $Z\le k$. Duplicating an observer changes no bound. Excess is signed if there is unused mass. A nonnegative allowance replaces $\log Z$ by its positive part. These are ideal lengths for partner indices on one graph with a designated query. They do not describe arbitrary raw objects.

\subsection{A smaller coding cost need not mean higher accuracy}
On each of the earlier eleven-object graphs we used the original eight observers. We compared $R^*$, the arithmetic mean of $R^f$ rescaled to have largest row sum one, and a rule that uses the mean to choose among $y$ with $Z_y=Z$. It can choose a tied winner of an optimal code. We treat $Z_y-Z\le 10^{-12}$ as equality.

\tab[9.9]{\spread{lrrrrrr}\toprule
&\multicolumn{2}{c}{Worst excess (bits)}&\multicolumn{3}{c}{Correct (\%)}&One possible\\
\cmidrule(lr){2-3}\cmidrule(lr){4-6}
Panel & $R^*$ & Mean & $R^*$ & Restricted & Mean & winner (\%)\\\midrule
Original &0.854&2.070&84.04&86.55&87.84&37.59\\
Fresh draws &0.854&2.077&83.89&86.42&87.79&37.75\\
Changed sources &0.843&2.114&82.87&85.54&86.68&38.17\\\bottomrule\done}
\tc{Retrospective comparisons on 22,400 decisions per panel. Bit columns average graphwise maxima. Unlike \sref{ap:graph}, these rules combine directions within each observer before comparing observers.}

On fresh draws the restricted choice gained 2.52 points $[2.23,2.82]$ over $R^*$ and lost 1.38 $[1.18,1.58]$ to the mean. Allowing the mean's first choice cost only 0.00124 extra bits on average. Preserving \emph{all} its scores cost more. We checked 420 cases by linear programming. Intervals use paired episode resampling as in \sref{ap:cells}. On the 37.75\% of fresh queries with a forced winner, that winner was correct 90.53\% of the time. Unanimity among optimal codes can coexist with a wrong decision.
\pg

\section{What is gained by combining observers?}\label{ap:extra}
\subsection{Sensitivity to the mixture of tasks}
In test II the five families contain 3, 2, 9, 4 and 2 settings respectively. The main analysis gives each setting weight $1/20$. Giving each family weight $1/5$ instead gives each of its $n$ settings weight $1/(5n)$. Figure~\ref{fig:gaps} shows gains within tasks.

\tab[10.1]{\spread{lrrrr}\toprule
Weighting & One method & Average rank & Difference [95\%] & Choose on I\\\midrule
By setting &78.93&79.54&$+0.61\ [0.35,0.87]$&80.43\\
By family &78.21&77.60&$-0.61\ [-0.87,-0.34]$&78.87\\\bottomrule\done}
\tc{First-choice accuracy (\%) and differences in points. In the last column we let the average ranking compete with individual methods on test I. Only language selected it. We devised this alternative after seeing test II. Test III evaluates it prospectively.}

Using the best individual method in each test II setting gives 80.07\% in hindsight. Requiring the same method throughout each family reduces this to 79.72\%. Choosing the family winner from test I reduces it to 78.93\%. Thus choosing the wrong method within a family cost more than sharing a method. Allowing the average ranking as well raises the per-setting benchmark to 81.36\%.

\subsection{The cost of hearing a second opinion}
A and B here denote the top two individual methods by mean test I accuracy within each family. They are unrelated to the groups in \sref{ap:rule}. On a tie each observer picks uniformly and independently. We integrate over the draws. A runner-up is selected uniformly among the best remaining candidates of the same observer. Every method in the last three columns adds a second name exactly when the two first choices differ.

\tab[9.75]{\spread{llrrrrr}\toprule
Family & A / B & Disagree & A alone & A list & B list & Both firsts\\\midrule
Printed symbols & Edges / Pixels &4.55&94.33&95.87&94.75&95.58\\
Redrawn icons & Edges / Local &55.18&40.85&50.60&60.43&58.75\\
Language & T3 / K2 &7.95&77.21&78.85&78.16&78.64\\
Python modules & T5 / K2 &10.92&80.85&83.32&83.18&83.58\\
English projects & K2 / T3 &1.27&97.80&98.15&98.14&98.23\\\bottomrule\done}
\tc{Percentages. Disagree measures how often a second name is requested. Other columns measure inclusion of the true answer. Method keys follow \sref{ap:ledger}. The list from B alone did better on icons. For languages A's runner-up was more useful than B's first choice.}

Overall the two first choices gained 0.74 points $[0.64,0.84]$ over A's list and 0.27 $[0.16,0.37]$ over B's. The gain over A's list is concentrated in icons. These comparisons match the number of names, conditional on a shared decision to expand the list. They require both observers. All intervals here resample 200 whole episodes per setting 10,000 times in pairs, holding methods and sources fixed.

\side{A decision with costs}Let $d$ be the probability of disagreement and $g$ the probability that B alone is right. Adding B to A saves $g$ misses and generates $d-g$ extra incorrect names per query. For costs $c_m,c_f$ respectively the expected saving is $g c_m-(d-g)c_f$. This calculation omits computation cost and assumes the true class is present. The rates must come from similar earlier tasks or explicitly stated assumptions.
\pg

\phantomsection\pdfbookmark[1]{Checks for using the methods}{checks}
\section*{Checks for using the methods}\label{ap:diagnostics}
\subsection*{How much does checking the reverse direction add?}
Using the eight original comparisons in Supplements~\ref{ap:old}--\ref{ap:cells}, write $p=p_f(r\mid q)$ and $u=p_f(q\mid r)$. Combine directions within each observer before taking the maximum or arithmetic mean across observers. The maximum of the minima has the same ranking as $R^*$ in \sref{ap:finite}. \sref{ap:graph} also studies combining observers before directions.

\tab[10.2]{\spread{lrrrr}\toprule
&\multicolumn{2}{c}{Fresh draws}&\multicolumn{2}{c}{Changed resources}\\
\cmidrule(lr){2-3}\cmidrule(lr){4-5}
Score & Maximum & Mean & Maximum & Mean\\\midrule
Forward $p$ &81.96&87.48&80.57&85.95\\
Reverse $u$ &74.05&84.17&73.48&83.02\\
Larger description cost, $\min(p,u)$ &83.89&87.79&82.87&86.68\\
Average description cost, $\sqrt{pu}$ &83.79&87.98&82.78&86.85\\\bottomrule\done}
\tc{First-choice accuracy on 22,400 decisions per panel. Rows two to four use reverse information. The geometric mean is evaluated as a ranking score. It need not meet the two coding budgets.}

Relative to forward scores alone, taking the smaller probability gained 1.93 points $[1.51,2.36]$ with the maximum and 0.31 $[0.05,0.57]$ with the mean on fresh draws. The gains were 2.30 $[1.89,2.71]$ and 0.74 $[0.46,1.01]$ on changed resources. The reverse direction can help assess a reference that matches many candidates. Averaging observers helped more on these tasks.

\subsection*{When to question the answer}
On fresh draws the optimal codes in \sref{ap:finite} forced a unique winner for 8,457 queries. Accuracy there was 90.53\%. Keep the same number in each condition by the gap between the two largest log scores of $R^*$, sharing ties at the boundary. Accuracy rises to 96.64\%. On changed resources the two rates were 90.48\% and 96.07\%. Matching the counts requires a batch.

An alternative fixes the threshold at the original panel's gap for the same overall retained count, about 1.16 bits. This needs no answer labels and can be applied to one query at a time. It retained 37.51\% at 98.32\% accuracy on fresh draws and 37.82\% at 98.37\% on changed resources. The mix of retained tasks changes. This threshold has no calibration guarantee on a new source or on the scores in the kit.

\subsection*{Controls for choosing methods and lists}
Selecting one method per medium on test I chose edges for images and order-two coding for text. Selecting per family gained 0.83 points $[0.67,0.98]$ on test II. The gain came entirely from language and software modules. For the additional list control, sum the two midranks and take the top two candidates only on disagreement. Divide credit equally for slots tied at the cutoff. Both first choices minus this control gave $-0.012$ points $[-0.089,0.061]$. Omitting the two icon settings changed the gain over A's own list from $+0.74$ to $-0.085$ points.

\brief{These are retrospective checks on existing decisions. Intervals use 10,000 paired resamples of complete episodes within each fixed setting. They omit variation from selecting analyses, training sources and future domains. The kit was separately checked against 22,000 individual scores in episode one of all 20 transfer settings. Both the selected rule and the rank pool reproduced every top set.}

\end{document}